\pdfoutput=1
\documentclass[10pt,a4paper]{dukenlp}

\usepackage[numbers]{natbib}

\usepackage{amsmath,amsfonts,bm}

\def\eqref#1{equation~\ref{#1}}

\def\1{\bm{1}}

\DeclareMathAlphabet{\mathsfit}{\encodingdefault}{\sfdefault}{m}{sl}
\SetMathAlphabet{\mathsfit}{bold}{\encodingdefault}{\sfdefault}{bx}{n}

\usepackage{xspace}
\usepackage{bbm}
\usepackage{tikz}
\usetikzlibrary{arrows.meta}
\usepackage[export]{adjustbox}
\usepackage{placeins}
\usepackage{multirow}
\usepackage{capt-of}
\usepackage{float}
\usepackage{xurl}
\usepackage{flafter}
\usepackage[most]{tcolorbox}
\usepackage[capitalise,noabbrev,sort]{cleveref}

\hypersetup{
  pdfauthor={Yufa Zhou, Yu Li},
  pdftitle={The Arithmetic of LLM Post-Training: Merging and Distillation on a Moving Recipient}
}

\theoremstyle{plain}

\newtheorem{proposition}{Proposition}

\theoremstyle{definition}
\newtheorem{definition}{Definition}
\theoremstyle{remark}

\crefname{theorem}{Theorem}{Theorems}
\crefname{proposition}{Proposition}{Propositions}
\crefname{corollary}{Corollary}{Corollaries}
\crefname{lemma}{Lemma}{Lemmas}
\crefname{definition}{Definition}{Definitions}
\crefname{remark}{Remark}{Remarks}

\newcommand{\ci}[1]{{\scriptsize\textcolor{black!55}{$#1$}}}
\definecolor{takeaccent}{HTML}{1B7F79}
\definecolor{takeback}{HTML}{EEF6F5}
\definecolor{qboxaccent}{RGB}{31,95,165}
\definecolor{qboxback}{RGB}{240,244,250}

\newcommand{\Ein}{\mathcal{E}_{\mathrm{in}}}
\newcommand{\Eext}{\mathcal{E}_{\mathrm{ext}}}
\newcommand{\dR}[1]{\Delta^{\mathrm{R}}_{#1}}
\newcommand{\dO}[1]{\Delta^{\mathrm{O}}_{#1}}
\newcommand{\cn}[1]{\ding{\numexpr181+#1\relax}}

\newtcolorbox{questionbox}{
  enhanced, breakable,
  colback=qboxback,
  colframe=qboxaccent,
  boxrule=0pt, leftrule=2.5pt,
  arc=2pt,
  left=12pt, right=10pt, top=7pt, bottom=7pt,
  fontupper=\itshape,
}

\newtcolorbox{takeaway}[1]{
  enhanced, breakable,
  colback=takeback, colframe=takeaccent, colbacktitle=takeaccent, coltitle=white,
  boxrule=0.4pt, arc=1.5pt,
  left=6pt, right=6pt, top=3pt, bottom=3pt, before skip=5pt, after skip=5pt,
  fonttitle=\bfseries\small, title={#1},
  before upper={\setlength{\parindent}{0pt}\small}
}

\title{The Arithmetic of LLM Post-Training:\\Merging and Distillation on a Moving Recipient}

\date{}
\author[1]{Yufa Zhou}
\author[2]{Yu Li}
\affil[1]{Duke University}
\affil[2]{George Washington University\protect\\\texttt{yufa.zhou@duke.edu}, \texttt{yul@gwu.edu}}

\begin{document}

\maketitle

\begin{abstract}
Post-training pipelines chain supervised fine-tuning (SFT), reinforcement learning with verifiable rewards (RLVR), and on-policy distillation (OPD), yet how an update learned along one training lineage composes with a model advancing along another remains open.
On Qwen3 models from 0.6B to 8B parameters, we transfer a fixed RLVR or OPD update from one source lineage, via merging or distillation, onto successive checkpoints of a peer lineage differing only in random seed.
Transferred updates stay portable across lineages and preserve their teacher's problem-level signature across both gained and lost problems.
Direct addition depends sharply on recipient progress: the same RLVR or OPD update improves early checkpoints while degrading mature ones as the recipient's retained own update suppresses further gains.
Once direct addition turns harmful, zero-cost weight averaging outperforms same-size peer distillation by up to 7.9 points across mature recipients and matches or exceeds TIES merging, while distilling from a larger teacher remains competitive.
Decomposing accuracy into teacher-only and recipient-only strata explains this shift: as the recipient matures, teacher-only opportunity shrinks while recipient-only capability grows, and peer distillation forfeits items that weight averaging preserves.
Post-training updates thus do not compose linearly; their net effect depends jointly on the transferred update and the recipient's accumulated capabilities.
Code and analysis data are available at \url{https://github.com/MasterZhou1/posttrain-arithmetic}.
\end{abstract}


\begin{figure}[H]
\centering
\begin{minipage}[t]{0.52\linewidth}\vspace{0pt}
\vspace*{2.5pt}{\fontencoding{T1}\fontfamily{qpl}\fontsize{9.2}{10.5}\selectfont\color[HTML]{404040}a\hspace{5pt}Peer lineages and transfer operations}\par\vspace{3pt}
\includegraphics[width=\linewidth]{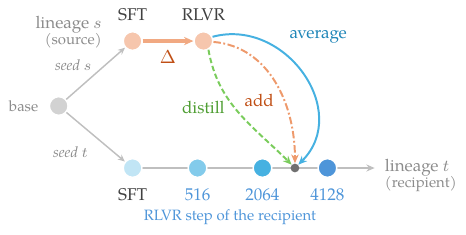}
\end{minipage}\hfill
\begin{minipage}[t]{0.46\linewidth}\vspace{0pt}
\includegraphics[width=\linewidth]{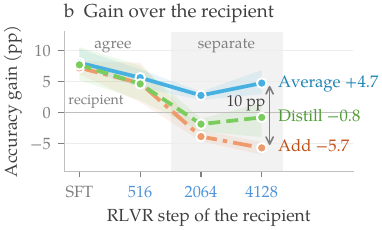}
\end{minipage}
\vspace{6pt}
\caption{The same RLVR update helps early recipients but degrades mature ones under direct addition, separating weight averaging from peer distillation. (a) Two 0.6B peer lineages differ only in seed; source update $\Delta$ of lineage $s$ is added to, averaged with, or distilled into lineage $t$ along its RLVR trajectory. (b) Accuracy gains agree early and separate later, reaching $+4.7$~pp for averaging versus $-0.8$~pp for distillation and $-5.7$~pp for addition at maturity (means and shaded ranges over directed pairs and evaluation sets).}
\label{fig:teaser}
\end{figure}

\section{Introduction}
\label{sec:intro}

Post-training of large language models typically chains supervised fine-tuning (SFT), reinforcement learning with verifiable rewards (RLVR), and on-policy distillation (OPD) \citep{guo2025deepseekr1,yang2025qwen3}.
Each stage induces a parameter difference relative to its starting checkpoint, and practitioners reuse these updates across several workflows.
Model merging adds, scales, or averages fine-tuning updates as task vectors \citep{ilharco2023task,yadav2023ties,wortsman2022soups}, OPD transfers behavior from a separately trained teacher onto an active student \citep{agarwal2024gkd,yang2025qwen3}, and checkpoint fusion blends a trained model back toward its earlier initialization \citep{liu2026rejuvenation}.
Understanding when combining two post-training updates yields additive gains defines the central compositional problem studied in this work.

Standard task-vector merging treats parameter updates as portable linear displacements across checkpoints.
Yet evidence from SFT-to-RL handoffs points to stronger path dependence: the state left by one stage constrains subsequent optimization, and over-trained SFT checkpoints lose plasticity under RL \citep{liu2026rejuvenation,kang2025quagmires}.
How merging and distillation behave when applied to a moving recipient, evaluated across successive steps of its own RLVR trajectory, therefore remains open.
Studying this question requires a second, independently trained peer lineage, because within a single lineage the final RLVR checkpoint equals the SFT checkpoint plus its own update.
Cross-lineage transfer also reflects realistic training pipelines that merge parallel training runs \citep{wortsman2022soups} or distill students from same-program teachers trained concurrently \citep{yang2025qwen3}.
In our design, peer lineages share the same base model, data order, and optimization protocol while differing solely in random seed (\cref{fig:teaser}a), isolating the recipient's training progress as the governing variable.

Our experimental study of merging and distillation across recipient checkpoints answers three questions:
\begin{questionbox}
\cn{1}~Do RLVR and OPD updates transfer their teacher's problem-level signature when added to an independent lineage?\\[2pt]
\cn{2}~How does recipient progress alter direct addition, and does this depend on whether the update came from RLVR or OPD?\\[2pt]
\cn{3}~As a recipient matures, when does weight averaging outperform distillation from the same peer teacher?
\end{questionbox}

First-order task arithmetic provides a concise framework for connecting these three questions \citep{ortizjimenez2023tangent}.
For a checkpoint $\theta$ with expected accuracy $J(\theta)$ and a transferred update $\Delta$ learned on another lineage, scaling $\Delta$ by $\alpha$ shifts accuracy by
\begin{equation}
J(\theta+\alpha\Delta)-J(\theta)=\underbrace{\alpha\,\langle\nabla J(\theta),\Delta\rangle}_{\text{first-order transfer}}+\,\underbrace{O(\alpha^{2})}_{\text{nonlinear}}.
\label{eq:firstorder}
\end{equation}
The linear term transfers the source update near the checkpoint where it was formed, whereas the higher-order remainder reflects how the moved recipient responds.
As the recipient advances along its own RLVR trajectory, the linear gain should diminish and the nonlinear remainder should dominate at full scale.

Across Qwen3 models from 0.6B to 8B parameters, our experiments on peer lineages establish four findings.
\begin{itemize}[leftmargin=1.25em, itemsep=1.5pt, topsep=2pt]
\item \textbf{Post-training updates carry lineage-portable teacher signatures.}
RLVR and OPD updates lift independent early checkpoints through their direction---preserved under leading singular-value projection, erased by sign shuffling, and flipped by negation---and reproduce both gained and lost problems of their teacher's distilled students (\cref{sec:transfer}).

\item \textbf{Direct addition flips from helpful to harmful as the recipient matures.}
Direct addition degrades monotonically along the RLVR trajectory and hurts mature checkpoints across all scales for both RLVR and OPD updates, while halving the recipient's own update restores large gains in every mature pair (\cref{sec:state,sec:composition}).

\item \textbf{Weight averaging overtakes same-size peer distillation once recipient-only capability grows.}
Averaging and peer OPD match early but separate once addition turns negative, where zero-cost averaging leads across sizes and matches or beats TIES; peer OPD trades teacher-only gains for persistent recipient-only losses, while only a larger teacher cuts forfeiture enough to compete (\cref{sec:online,sec:replication}).

\item \textbf{The transition holds at fixed margin, under sampled rollouts, in soups, and across domains.}
Three-lineage regressions confirm the late-recipient penalty at fixed teacher margin, sampled pass probabilities verify \cref{prop:firstorder}, equal-compute two-run soups beat single full-length runs in 24 of 28 comparisons, and a cross-domain code update hurts mature math recipients far less than a same-task update (\cref{sec:generality}).
\end{itemize}


\section{Related Work}
\label{sec:related}

\paragraph{Interaction of post-training stages.}
Prior work on the SFT-to-RL transition documents a split between memorization and generalization \citep{chu2025sftmemorizes} and shows that higher SFT scores can precede weaker RL returns \citep{kang2025quagmires}.
Follow-up studies demonstrate order sensitivity between OPD and RLVR \citep{li2026sequential} and link over-trained SFT checkpoints to plasticity loss under subsequent RL \citep{liu2026rejuvenation}, paralleling plasticity decay in continual learning \citep{dohare2024plasticity}.
Recent work examines sequential handoffs among SFT, RLVR, and OPD by varying stage ordering and duration under aggregate accuracy metrics \citep{Acikgoz2026UnderstandingTS}.
Our study complements sequential stage scheduling by isolating cross-lineage transfer onto checkpoints saved along an active RLVR trajectory and tracking problem-level gains and losses.

\paragraph{On-policy distillation.}
On-policy distillation optimizes a student on its own rollouts using token-level supervision from a frozen teacher \citep{agarwal2024gkd,gu2024minillm,song2026opdsurvey}, and modern post-training pipelines routinely pair students with teachers from the same model family \citep{yang2025qwen3}.
Recent analyses probe teacher choice, teachability, and token-level advantage signals \citep{li2026rethinkingopd,li2026everycoin,ding2026doesopd,wang2026teachability,feng2026directopd,yu2026w2sopd}.
Keeping the teacher fixed across checkpoints of a moving student exposes a distinct failure mode: peer distillation continues forfeiting problems solved only by the student as the teacher's advantage shrinks.

\paragraph{Model merging and task arithmetic.}
Task arithmetic combines fine-tuning differences via linear operations \citep{ilharco2023task}, mitigates parameter interference through trimming and sign alignment \citep{yadav2023ties,yu2024dare}, notes stronger mergeability for earlier task vectors \citep{zhou2025taskvectors}, and averages checkpoints trained from a shared initialization \citep{wortsman2022soups,jang2024modelstock,wang2026mergingscaling}.
Extrapolation along an optimization trajectory also exhibits diminishing optimal scaling as training progresses \citep{Zheng2024WeaktoStrongEE}.
Although RLVR and OPD updates concentrate in sparse subnetworks \citep{mukherjee2025subnetworks,balashov2025sparse,shen2026geometry,yu2026densesparse}, sparse updates can still interfere destructively when merged \citep{wu2026sparsitycurse}, whereas weight averaging can combine complementary features learned across seeds \citep{allenzhu2020ensemble}.
Evaluating fixed updates across a moving recipient separates update portability from recipient-side interference in weight space.


\section{Study Design}
\label{sec:framework}


\subsection{Peer Lineages and Moving Recipients}
\label{sec:setup}

Measuring how recipient progress affects update transfer requires independent peer lineages that share an identical starting model and training recipe.
Our primary sweep trains three Qwen3-0.6B lineages \citep{yang2025qwen3}, indexed by $r\in\{1,2,3\}$ (abbreviated L1, L2, and L3 in tables), starting from the same base checkpoint and running SFT followed by RLVR on identical data order under distinct random seeds.
Within lineage $r$, $S_r$ denotes the SFT checkpoint and $R_r[K]$ denotes the RLVR checkpoint saved after $K\in\{516,1032,2064,4128\}$ optimizer updates, with $R_r[0]=S_r$ and mature endpoint $R_r=R_r[4128]$ (\cref{fig:teaser}a).

Each post-training update is the parameter difference within one lineage: the RLVR update of lineage $s$ is $\dR{s}=R_s-S_s$, and the OPD update is $\dO{r,s}=O_{r\to s}-S_r$, where $O_{r\to s}$ is the checkpoint obtained by distilling $S_r$ under frozen teacher $R_s$.
Distilling all three SFT checkpoints under all three mature RLVR teachers creates a $3\times 3$ student-by-teacher matrix, allowing an OPD update to be transferred onto the third lineage that supplied neither its student nor its teacher.
Each directed pair $(t,s)$, written $t\!\leftarrow\!s$, designates source lineage $s$ (supplying the source update and frozen teacher $R_s$) and recipient lineage $t$ (providing checkpoints $R_t[K]$ along its RLVR trajectory).
Because both lineages share base weights, data order, and optimization settings, shifts in transfer along step $K$ isolate the role of recipient progress.

At 0.6B, the main trajectory analyses use lineages 1 and 2 in both directions, while lineage 3 enters the $3\times 3$ OPD matrix, six-pair mature distillation contrasts (\cref{tab:sixpair}), and multi-lineage replication across all six directed pairs in \cref{sec:generality}.
Matched lineage pairs at 1.7B and 8B test scaling behavior, a 4B pair provides a boundary check (\cref{app:ext}), and mature 1.7B checkpoints serve as larger teachers for 0.6B recipients.
SFT trains on 14{,}448 problems from OpenR1-Math-220k \citep{openr1math2025} using one verifier-correct solution per prompt.
Both RLVR (GRPO with binary verifier reward~\citep{shao2024deepseekmath,yu2025dapo}) and OPD (sampled-token on-policy distillation~\citep{gu2024minillm,agarwal2024gkd}) train on a disjoint set of 14{,}448 mathematics prompts \citep{yu2025dapo} using \texttt{verl} \citep{sheng2024hybridflow} with reasoning mode disabled.
Initial lineage training, the $3\times 3$ matrix, and six-pair contrasts use Protocol~1 (two passes), whereas the averaging-versus-distillation trajectory uses Protocol~2 (one pass with larger prompt batches and current-microbatch OPD loss normalization; \cref{app:implementation}).
Every checkpoint is evaluated by greedy accuracy $Y$ (in percentage points) on $\Ein$, comprising 1{,}024 in-distribution prompts disjoint from training, and $\Eext$, comprising 2{,}960 external competition math problems.
At 0.6B, SFT checkpoints score near $7\%$ on $\Ein$ and mature RLVR checkpoints reach $10\%$ to $17\%$; lineage 1 peaks on $\Ein$ at $K=2064$ before dipping slightly at $K=4128$, whereas lineage 2 improves through $K=4128$.

\subsection{Transfer Operations and Controls}
\label{sec:operations}

We compare four operations that transfer capability from source lineage $s$ to recipient lineage $t$: direct addition, weight averaging, TIES merging, and on-policy distillation.

\begin{definition}[Recipient, source update, and operations]
\label{def:objects}
At RLVR step $K$ of lineage $t$, the recipient checkpoint is $\theta=S_t+u_t(K)$ with own update $u_t(K)=R_t[K]-S_t$.
The transferred update $\Delta$ comes from source lineage $s$ with mature teacher $T=R_s$.
Each operation maps $\theta$ to a new checkpoint $\theta'$: addition at scale $\alpha$ produces $\theta+\alpha\Delta$, weight averaging produces $A_K=S_t+\tfrac12 u_t(K)+\tfrac12\Delta$, and distillation runs one pass under Protocol~2 (two under Protocol~1) of sampled-token OPD from $\theta$ under frozen teacher $\pi_T$ with per-token advantage
\begin{equation}
\hat a_j(x,y)=\log\pi_T(y_j\mid x,y_{<j})-\log\pi_\theta(y_j\mid x,y_{<j})
\label{eq:advantage}
\end{equation}
on tokens $y_j$ of student rollouts $y\sim\pi_\theta(\cdot\mid x)$.
We measure the accuracy shift of each operation relative to the receiving checkpoint as
\begin{equation}
g=Y(\theta')-Y(\theta).
\label{eq:gain}
\end{equation}
\end{definition}

Weight averaging takes the equal-weight average of $R_t[K]$ and $S_t+\Delta$, while TIES merging \citep{yadav2023ties} replaces direct addition with magnitude trimming and sign-aligned aggregation.
To isolate causal mechanisms, each operation is paired with targeted controls (\cref{tab:ops}).
Update direction is verified via coordinate-wise random sign flips, top-$90\%$ squared singular-value projection per weight matrix, and full negation $-\Delta$.
Reduced scales $\alpha\in\{0.25,0.5\}$ test for overshooting, while own-direction extension lengthens $u_t(K)$ by the norms of $0.25\Delta$ and $0.5\Delta$ to separate generic step-size cost from cross-lineage interference.
The half-own control $H_K=S_t+\tfrac12 u_t(K)$ checks whether averaging succeeds only by retreating toward SFT.
Finally, distilling under the recipient's own frozen checkpoint (self-teacher) measures drift, isolating the peer teacher's net effect as peer-teacher minus self-teacher accuracy.

\subsection{Problem-Level Stratum Decomposition}
\label{sec:arithmetic}

Aggregate accuracy changes can mask large offsetting gains and losses across individual items, so we partition evaluation prompts according to which model solves them.

\begin{definition}[Problem strata]
\label{def:strata}
Let $c_\theta(x)\in\{0,1\}$ denote greedy correctness of checkpoint $\theta$ on problem $x\in\mathcal{X}$ with $|\mathcal{X}|=N$, so that $Y(\theta)=\tfrac{100}{N}\sum_{x}c_\theta(x)$.
The pair $(\theta,T)$ partitions $\mathcal{X}$ into four disjoint strata: teacher-only $\mathcal{U}_T=\{x:c_T(x)=1,c_\theta(x)=0\}$, recipient-only $\mathcal{U}_R=\{x:c_T(x)=0,c_\theta(x)=1\}$, both-solved $\mathcal{U}_B=\{x:c_T(x)=c_\theta(x)=1\}$, and neither-solved $\mathcal{U}_N=\{x:c_T(x)=c_\theta(x)=0\}$.
Each stratum has weight $w_\sigma(\theta)=|\mathcal{U}_\sigma|/N$, and an operation mapping $\theta$ to $\theta'$ induces stratum rate $r_\sigma=\tfrac{100}{|\mathcal{U}_\sigma|}\sum_{x\in\mathcal{U}_\sigma}\bigl(c_{\theta'}(x)-c_\theta(x)\bigr)$.
\end{definition}

\begin{proposition}[Stratum accounting identity; proof in \cref{app:proofs}]
\label{prop:split}
For every transfer operation,
\begin{equation}
g=\sum_{\sigma\in\{T,R,B,N\}}w_\sigma(\theta)\,r_\sigma,
\label{eq:strata}
\end{equation}
and comparing two recipient steps with weights $w_\sigma,w'_\sigma$ and rates $r_\sigma,r'_\sigma$ yields
\begin{equation}
g'-g=\underbrace{\sum_\sigma (w'_\sigma-w_\sigma)\,r_\sigma}_{\text{stratum weights shift}}+\underbrace{\sum_\sigma w_\sigma\,(r'_\sigma-r_\sigma)}_{\text{operation rates shift}}+\sum_\sigma (w'_\sigma-w_\sigma)(r'_\sigma-r_\sigma).
\label{eq:split}
\end{equation}
\end{proposition}

The product $w_\sigma r_\sigma$ gives the net contribution of stratum $\sigma$ to $g$.
Teacher-only problems $\mathcal{U}_T$ define the pool of capabilities an operation can acquire from $T$, whereas recipient-only problems $\mathcal{U}_R$ define capabilities the recipient can lose that $T$ does not solve.
As RLVR progresses from $K=516$ to $K=4128$, the recipient's solved set expands, shrinking $w_T$ and growing $w_R$.
At the operation level, $r_T \ge 0$ measures teacher-only acquisition (accuracy on $\mathcal{U}_T$) and $-r_R \ge 0$ measures recipient-only forfeiture, corresponding to recipient-only retention $100+r_R$ (accuracy on $\mathcal{U}_R$); an operation trades strata when positive $r_T$ coincides with large forfeiture $-r_R$.
In all RLVR trajectory analyses below, strata are defined dynamically at step $K$ from $R_t[K]$ and $R_s$.

\subsection{First-Order Transfer Bound}
\label{sec:predictions}

\begin{proposition}[First-order addition bound]
\label{prop:firstorder}
Let $v(x,y)\in\{0,1\}$ be the verifier reward, $p_x(\theta)=\mathrm{E}_{y\sim\pi_\theta(\cdot\mid x)}[v(x,y)]$, and $J(\theta)=\mathrm{E}_x[p_x(\theta)]$ be the RLVR objective whose greedy readout is $Y$.
If $\pi_\theta$ is twice differentiable in $\theta$, then for every scale $\alpha$ some $\tilde\theta$ on the segment between $\theta$ and $\theta+\alpha\Delta$ satisfies $J(\theta+\alpha\Delta)-J(\theta)=\alpha\langle\nabla J(\theta),\Delta\rangle+\tfrac{\alpha^{2}}{2}\Delta^{\top}\nabla^{2}J(\tilde\theta)\Delta$.
Defining the Fisher matrix $F_x(\theta)=\mathrm{E}_{y}[\nabla\log\pi_\theta\,\nabla\log\pi_\theta^{\top}]$, every problem satisfies the first-order bound
\begin{equation}
\lvert\langle\nabla p_x(\theta),\Delta\rangle\rvert\le\sqrt{p_x(\theta)\,(1-p_x(\theta))}\;\sqrt{\Delta^{\top}F_x(\theta)\,\Delta}.
\label{eq:bound}
\end{equation}
\end{proposition}

Linear task-arithmetic approximations remain reliable near the initialization where the update was formed \citep{ortizjimenez2023tangent}.
\Cref{eq:bound} further restricts first-order gains to problems whose recipient pass probability $p_x(\theta)$ lies away from zero and one.
Because RLVR sharpens policy distributions toward extreme pass probabilities over training \citep{yue2025rlvrreasoning}, first-order acquisition weakens on mature recipients, leaving the second-order remainder to govern full-scale addition and potentially erase previously solved problems (\cref{sec:generality:passk}).

Combining \cref{prop:split,prop:firstorder} with the OPD token advantage in \cref{eq:advantage} yields three testable expectations, evaluated in \cref{sec:results}.
First, near its origin checkpoint, a transferred update should raise probability on its teacher's solved set and reproduce the problem-level signature of that teacher's distilled students.
Second, as recipient progress grows, acquisition $r_T$ of a fixed source update should decline while recipient-only forfeiture $-r_R$ persists, driving net addition gain negative once $w_R$ approaches $w_T$.
Third, because OPD assigns negative advantages on tokens preferred only by the student, peer distillation should continue forfeiting recipient-only problems as $K$ increases, whereas weight averaging preserves half of the recipient's own update and should overtake same-size distillation once $\mathcal{U}_R$ grows large.


\section{Transfer and Composition Along a Moving Recipient}
\label{sec:results}

\subsection{Portability and Teacher Signature}
\label{sec:transfer}
\label{sec:transfer:fingerprint}
\label{sec:transfer:portable}

\begin{table}[t]
\centering
\footnotesize
\setlength{\tabcolsep}{4.5pt}
\renewcommand{\arraystretch}{1.10}
\caption{RLVR and OPD updates transfer substantial gains to independent checkpoints through their direction. Entries report addition gain $g(\theta;\tau(\Delta))$ (\cref{eq:gain}) averaged over the six directed pairs of three 0.6B lineages (three source lineages on base $\theta_0$), in percentage points with 95\% problem-level bootstrap intervals.}
\label{tab:portability}
\begin{tabular}{@{}lllrlrl@{}}
\toprule
Source update $\Delta$ & Recipient $\theta$ & Transform $\tau$ & \multicolumn{2}{c}{$\Ein$} & \multicolumn{2}{c}{$\Eext$} \\
\midrule
$\dR{s}$ & $S_t$ & identity & $5.88$ & \ci{[4.54,\,7.29]} & $5.90$ & \ci{[5.04,\,6.72]} \\
$\dR{s}$ & $\theta_0$ & identity & $3.61$ & \ci{[1.73,\,5.57]} & $2.02$ & \ci{[0.91,\,3.15]} \\
$\dR{s}$ & $\theta_0$ & projection (90\% per matrix) & $4.66$ & \ci{[2.60,\,6.71]} & $1.75$ & \ci{[0.57,\,2.85]} \\
$\dR{s}$ & $\theta_0$ & sign shuffle & $-0.39$ & \ci{[-1.92,\,1.11]} & $-0.26$ & \ci{[-1.15,\,0.59]} \\
$\dR{s}$ & $\theta_0$ & negation & $-8.11$ & \ci{[-10.03,\,-6.28]} & $-11.51$ & \ci{[-12.71,\,-10.25]} \\
\addlinespace[3pt]
$\dO{r,s}$ & $S_q$ & identity & $7.00$ & \ci{[5.60,\,8.43]} & $5.91$ & \ci{[5.10,\,6.79]} \\
$\dO{r,s}$ & $S_q$ & projection (90\% per matrix) & $6.46$ & \ci{[5.11,\,7.88]} & $6.12$ & \ci{[5.31,\,6.99]} \\
$\dO{r,s}$ & $S_q$ & sign shuffle & $\phantom{+}0.00$ & \ci{[-0.75,\,0.80]} & $0.08$ & \ci{[-0.37,\,0.54]} \\
$\dO{r,s}$ & $S_q$ & negation & $-6.07$ & \ci{[-7.29,\,-4.87]} & $-9.70$ & \ci{[-10.65,\,-8.72]} \\
\bottomrule
\end{tabular}
\end{table}

Post-training updates carry their teacher's problem-level behavior across independent lineages: across the $3\times 3$ student-by-teacher OPD matrix, final accuracy tracks the teacher column rather than the student's starting lineage (\cref{tab:matrix}).
The teacher column accounts for $98\%$ of endpoint variance on $\Ein$ and $96\%$ on $\Eext$, and matching a student with the teacher from its own lineage stays within $0.13$ percentage points of off-diagonal pairs.
Even though the three peer lineages differ only in random seed, students trained under the strongest mature RLVR teacher outscore those trained under the weakest by roughly $7$ percentage points on $\Ein$, with every student preserving the same ranking of teachers.
When an OPD update learned on one pair of lineages is added to the SFT checkpoint of the third lineage, its problem-level changes align closely with direct distillation of that checkpoint under the same teacher (\cref{tab:fingerprint}).
Jaccard overlap is $1.6$ to $1.9$ times higher on gained problems ($0.34$ to $0.48$ compared with $0.19$ to $0.29$ under an unrelated teacher) and stays consistently higher on lost problems ($0.52$ to $0.56$ compared with $0.41$ to $0.48$).
Because shared losses cannot be explained by teacher strength alone, the update carries a specific problem-level signature of its teacher.

Both RLVR and OPD updates transfer substantial accuracy gains to early checkpoints of independent lineages (\cref{tab:portability}).
Adding a source RLVR update lifts a peer SFT checkpoint by $5.9$ percentage points on both $\Ein$ and $\Eext$, and lifts even the pre-SFT base checkpoint by $3.6$ percentage points on $\Ein$.
Similarly, transferring an OPD update to the third lineage's SFT checkpoint adds $7.0$ percentage points on $\Ein$ and $5.9$ on $\Eext$.
Structural controls confirm that update direction drives transfer: projecting each weight matrix onto the singular directions carrying $90\%$ of squared singular values retains nearly the full gain (within $0.5$ points of identity across both sets).
By contrast, coordinate-wise random sign shuffling collapses the shift to within half a point of zero, and negating the update produces losses of $6$ to $12$ percentage points.
Parameter geometry shows that the OPD update reproduces teacher behavior while staying distinct from the teacher's weights (\cref{app:geometry}).
Its cosine similarity with the teacher's RLVR update averages $0.43$, and regressing it onto the teacher's RLVR update and the SFT difference leaves $82\%$ of its norm energy unexplained.

\begin{takeaway}{Takeaway 1: Post-training updates carry their teacher's problem-level signature across lineages.}
Added to an early checkpoint of a separate lineage, an RLVR or OPD update transfers accuracy gains through its direction and reproduces the specific gains and losses of its teacher's distilled students.
\end{takeaway}

\subsection{Recipient-Dependent Sign Reversal}
\label{sec:state}
\label{sec:state:trajectory}
\label{sec:state:controls}

\begin{figure}[t]
\centering
\includegraphics[width=\linewidth]{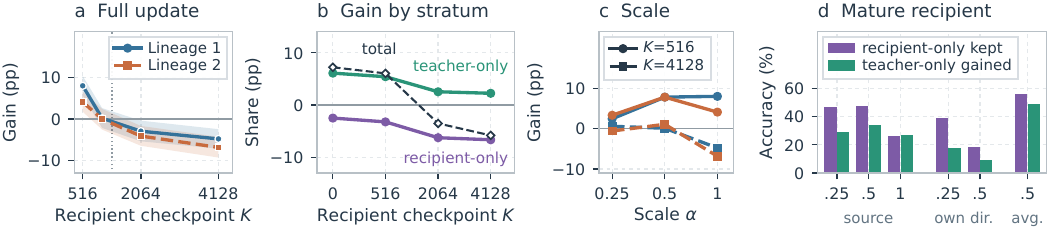}
\caption{Adding a fixed RLVR update flips from positive on early recipients to harmful on mature ones as teacher-only gains fall below recipient-only losses ($\Ein$; $\Eext$ in \cref{fig:ext}). (a) Full-scale addition of $\dR{s}$ declines steadily with step $K$ and turns harmful past $K=1032$. (b) Stratum decomposition averaged over both directions shows shrinking teacher-only gains and growing recipient-only losses pulling net change below zero. (c) Scaling $\alpha\in\{0.25,0.5,1\}$ improves the early checkpoint ($K=516$) at every value while failing to help the mature checkpoint ($K=4128$). (d) On mature lineage 1, own-direction extension loses more recipient-only problems and gains fewer teacher-only problems than an equal-norm source step, whereas weight averaging retains both.}
\label{fig:state}
\end{figure}

Adding a fixed source RLVR update $\dR{s}$ to checkpoints $R_t[K]$ along the recipient's RLVR trajectory reverses its effect from strongly positive to harmful (\cref{fig:state}a, \cref{tab:main_stage}).
On Qwen3-0.6B, full-scale addition raises lineage-1 accuracy from $9.2\%$ to $17.2\%$ at $K=516$ on $\Ein$, drops accuracy from $16.7\%$ to $13.8\%$ at $K=2064$, and degrades the mature checkpoint from $14.9\%$ to $10.2\%$ at $K=4128$, with matching drops in the reverse direction and on $\Eext$.
The same sign reversal recurs across all mature 1.7B and 8B pairs (\cref{sec:further}) and persists at fixed teacher margin across three independent lineages per size (\cref{sec:generality:margin}).

Stratum accounting in \cref{fig:state}b and \cref{tab:stages} explains why net transfer flips sign.
Across every checkpoint, direct addition forfeits $57\%$ to $81\%$ of recipient-only problems (retaining $19\%$ to $43\%$ in \cref{tab:stages}), whereas acquisition of teacher-only problems drops from $48\%$ to $59\%$ at $K=516$ down to $26\%$ to $30\%$ at $K=4128$.
Simultaneously, training progress narrows the teacher-only weight $w_T$ and expands the recipient-only weight $w_R$ until both sit between $6\%$ and $10\%$.
Once the two strata carry comparable weight, forfeiting roughly $70\%$ of $\mathcal{U}_R$ while acquiring $30\%$ of $\mathcal{U}_T$ yields a net loss.

Targeted controls trace this degradation to the recipient's mature state, not to overshooting or update origin.
Reducing the scaling coefficient to $\alpha\in\{0.25,0.5\}$ on mature recipients removes the sharp drop yet fails to produce consistent gains, while still trading recipient-only items for teacher-only ones (\cref{fig:state}c,d).
Extending the recipient's own update by half the norm of $\Delta$ costs $9.1$ and $11.4$ percentage points on $\Ein$ and $\Eext$ for lineage 1 ($4.1$ and $3.1$ for lineage 2), whereas adding $0.5\Delta$ shifts accuracy by at most $1.1$ points (\cref{tab:scale,tab:state,tab:state2}).
On lineage 1, own-direction extension retains far fewer recipient-only items ($19\%$ versus $47\%$) and acquires fewer teacher-only items than an equal-norm peer step.
Transferring a source OPD update follows the exact same reversal, dropping from a gain of $8.5$ points on the SFT checkpoint to a loss of $5.0$ points on the mature recipient (\cref{tab:state}).
In contrast, halving the recipient's own update before adding $0.5\Delta$ recovers large gains, raising accuracy to $21.8\%$ and $21.1\%$ on $\Ein$ (\cref{tab:main_stage}), which defines weight averaging $A_{4128}$.

\begin{takeaway}{Takeaway 2: The same post-training update helps early recipients and degrades mature ones.}
As recipient RLVR advances, direct addition of an RLVR or OPD update acquires fewer teacher-only problems while continuing to forfeit recipient-only ones, turning net transfer negative.
\end{takeaway}

\subsection{Weight Averaging and Peer Distillation}
\label{sec:online}
\label{sec:online:early}
\label{sec:online:mature}

\begin{figure}[htbp]
\centering
\includegraphics[width=\linewidth]{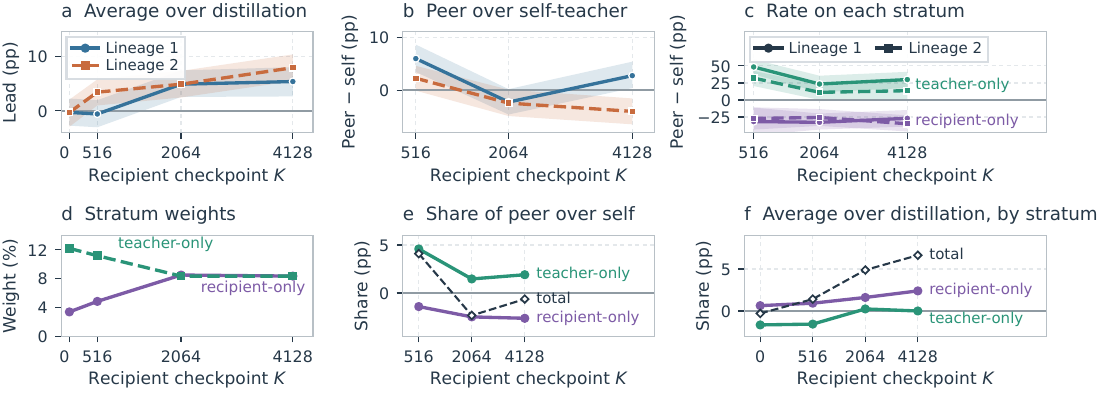}
\caption{Weight averaging overtakes same-size peer distillation from $K=2064$ onward because peer distillation continually forfeits recipient-only problems ($\Ein$). (a) Averaging and peer distillation track closely on early recipients before averaging opens a $5$ to $8$ point lead from $K=2064$ onward. (b) Peer-teacher minus self-teacher distillation declines sharply after $K=516$. (c, d) Across steps, peer-teacher forfeiture of recipient-only items stays near $30$ points while teacher-only acquisition drops and $w_R$ grows relative to $w_T$. (e) Teacher-only gains shrink toward recipient-only losses. (f) Averaging outperforms distillation primarily by preserving recipient-only items.}
\label{fig:stage}
\end{figure}

Comparing weight averaging $A_K$ against one-pass peer OPD across $K\in\{0,516,2064,4128\}$ shows that both operations track closely on early checkpoints and separate once direct addition turns negative (\cref{tab:main_stage}, \cref{fig:stage}a).
At $K=0$ and $K=516$ on Qwen3-0.6B, peer OPD matches or slightly edges out $A_K$ on lineage 1 ($17.6\%$ versus $17.3\%$ at $K=0$; $16.7\%$ versus $16.1\%$ at $K=516$ on $\Ein$).
From $K=2064$ onward, weight averaging leads peer distillation in every cell by $3.0$ to $7.9$ percentage points, reaching $21.8\%$ and $21.1\%$ at $K=4128$ on $\Ein$ compared with $16.4\%$ and $13.2\%$ for peer OPD, and $24.4\%$ and $24.0\%$ on $\Eext$ compared with $20.5\%$ and $18.9\%$.
Relative to self-teacher distillation, the peer teacher's net advantage drops from up to $+6.0$ points at $K=516$ down to between $-4.0$ and $+2.7$ points at maturity (\cref{fig:stage}b).
On mature 1.7B and 8B recipients, weight averaging similarly beats peer distillation across every evaluation set and direction (\cref{sec:further}).

\begin{table}[htbp]
\centering
\footnotesize
\setlength{\tabcolsep}{4.6pt}
\renewcommand{\arraystretch}{1.10}
\caption{Greedy accuracy (\%) of transfer operations along the recipient RLVR trajectory on Qwen3-0.6B for each recipient lineage (L1 = Lineage 1 paired with source Lineage 2; L2 = Lineage 2 paired with source Lineage 1) on both evaluation sets. \textbf{Bold} marks the highest same-size (0.6B) accuracy per row; the rightmost column reports distillation from a larger mature 1.7B teacher for reference. Self-teacher distillation begins at $K=516$.}
\label{tab:main_stage}
\begin{tabular}{@{}ll cc ccc cc c@{}}
\toprule
 & & \multicolumn{2}{c}{Baselines} & \multicolumn{3}{c}{Weight Merging} & \multicolumn{2}{c}{Same-Size OPD} & \multicolumn{1}{c}{Larger} \\
\cmidrule(lr){3-4}\cmidrule(lr){5-7}\cmidrule(lr){8-9}\cmidrule(l){10-10}
Recip. & Step $K$ & $R_t[K]$ & $H_K$ & Add & TIES & Avg $A_K$ & Self & Peer & 1.7B OPD \\
\midrule
\multicolumn{10}{@{}l}{\emph{$\Ein$ (1{,}024 in-distribution problems)}} \\
\multirow{4}{*}{L1}
 & $0$    & 7.0  & 7.0  & 15.3 & 16.9 & 17.3 & \textendash & \textbf{17.6} & 19.7 \\
 & $516$  & 9.2  & 9.1  & \textbf{17.2} & 17.0 & 16.1 & 10.7 & 16.7 & 20.4 \\
 & $2064$ & 16.7 & 13.2 & 13.8 & 19.5 & \textbf{20.0} & 17.4 & 15.1 & 21.8 \\
 & $4128$ & 14.9 & 13.5 & 10.2 & 19.6 & \textbf{21.8} & 13.7 & 16.4 & 21.3 \\
\cmidrule(l){2-10}
\multirow{4}{*}{L2}
 & $0$    & 7.4  & 7.4  & 13.6 & \textbf{15.0} & 14.6 & \textendash & 14.9 & 25.1 \\
 & $516$  & 10.3 & 9.0  & 14.4 & \textbf{17.7} & 15.6 & 10.0 & 12.2 & 25.2 \\
 & $2064$ & 15.7 & 14.3 & 11.6 & 18.2 & \textbf{18.7} & 16.2 & 13.8 & 23.9 \\
 & $4128$ & 17.2 & 14.9 & 10.4 & 19.8 & \textbf{21.1} & 17.2 & 13.2 & 25.0 \\
\midrule
\multicolumn{10}{@{}l}{\emph{$\Eext$ (2{,}960 external competition problems)}} \\
\multirow{4}{*}{L1}
 & $0$    & 12.9 & 12.9 & 21.0 & \textbf{22.0} & 20.1 & \textendash & 20.3 & 23.9 \\
 & $516$  & 14.4 & 12.9 & 19.5 & \textbf{21.4} & 20.5 & 14.4 & 20.4 & 25.8 \\
 & $2064$ & 21.6 & 18.6 & 17.6 & \textbf{23.6} & 23.5 & 21.4 & 20.5 & 25.7 \\
 & $4128$ & 19.2 & 20.2 & 14.4 & 22.9 & \textbf{24.4} & 19.4 & 20.5 & 24.3 \\
\cmidrule(l){2-10}
\multirow{4}{*}{L2}
 & $0$    & 12.5 & 12.5 & 18.7 & \textbf{20.4} & 19.8 & \textendash & 17.7 & 26.0 \\
 & $516$  & 16.1 & 14.1 & 17.8 & 20.0 & \textbf{20.2} & 15.8 & 19.1 & 26.6 \\
 & $2064$ & 21.0 & 18.1 & 16.4 & 22.3 & \textbf{23.8} & 21.4 & 18.0 & 27.6 \\
 & $4128$ & 21.0 & 20.3 & 14.5 & 23.8 & \textbf{24.0} & 20.0 & 18.9 & 29.4 \\
\bottomrule
\end{tabular}
\end{table}

Stratum decomposition shows that peer distillation loses ground through the same exchange mechanism seen in addition.
Relative to self-teacher distillation, peer OPD forfeits $22$ to $37$ percentage points of recipient-only problems across steps ($27$ to $35$ points at maturity) while its teacher-only acquisition drops from $K=516$ to $K=2064$ (\cref{fig:stage}c,d; six-pair verification in \cref{tab:sixpair}).
At $K=4128$, small net changes in aggregate accuracy conceal an internal trade relative to self-teacher distillation of $14$ to $34$ percentage points gained on teacher-only items against $27$ to $35$ points lost on recipient-only items (\cref{tab:stages}).
Weight averaging retains recipient-only capability through its half-weight on $u_t(K)$, outperforming peer OPD by $27$ to $34$ percentage points on $\mathcal{U}_R$ at maturity and also recovering additional problems solved by neither endpoint alone.

Control comparisons separate this effect from generic regularization or optimization artifacts.
Weight averaging beats the half-own control $H_K$ in all sixteen cells of \cref{tab:main_stage} (for example, $21.8\%$ versus $13.5\%$ at mature lineage 1 on $\Ein$), confirming that its gain goes well beyond retreating toward SFT.
In parameter space, peer OPD moves opposite to the recipient's own update (negative cosine across all 28 layers) while placing less than a fifth of its energy along the direction toward the teacher's weights (\cref{app:geometry}).
Zeroing negative token advantages in a positive-only OPD variant still forfeits most recipient-only problems (\cref{fig:online}), and intermediate saves show that weight averaging stays ahead from the first quarter of the distillation pass onward (\cref{app:dynamics}, \cref{tab:variants}).

\begin{takeaway}{Takeaway 3: Weight averaging overtakes same-size distillation as recipient-only capability grows.}
Peer distillation continually forfeits problems solved only by the recipient, whereas weight averaging preserves those capabilities alongside half of the transferred update.
\end{takeaway}

\FloatBarrier

\section{Scaling Interaction, Teacher Margin, and Merging Operators}
\label{sec:further}

\subsection{Own-Update Scaling Interaction}
\label{sec:composition}

\Cref{sec:results} established both transitions on 0.6B models; we next test directly on mature 1.7B and 8B recipients ($K=4128$) whether the recipient's retained own update suppresses transferred gains by varying separate scaling coefficients $S_t+a\,u_t+b\,\Delta$ with $a\in\{\tfrac12,1\}$ and $b\in\{0,\tfrac12,1\}$, covering both RLVR updates $\dR{s}$ and OPD updates $\dO{s,s}$.
We define the benefit of adding $b\Delta$ at own scale $a$ as $B(a,b)=Y(S_t+a\,u_t+b\,\Delta)-Y(S_t+a\,u_t)$ and the own-update interaction as $I(b)=B(1,b)-B(\tfrac12,b)$.

In \cref{tab:composition}, full-scale addition ($b=1$) at full own scale ($a=1$) degrades every mature recipient by $3.5$ to $13.4$ points (dropping 8B lineage 2 from $58.0\%$ to $45.1\%$ on $\Ein$), while half-scale addition ($b=\tfrac12$) returns accuracy near the unmerged recipient baseline ($57.6\%$).
Halving the recipient's own update ($a=\tfrac12$) unlocks consistent gains from the same half-scale source update ($b=\tfrac12$), surpassing both parent checkpoints.
Under this equal-weight average, mature 1.7B accuracy reaches $39.7\%$ and $40.5\%$ on $\Ein$ ($41.2\%$ and $41.3\%$ on $\Eext$), while mature 8B accuracy reaches $60.2\%$ and $61.3\%$ on $\Ein$ ($56.6\%$ and $57.1\%$ on $\Eext$).
Comparing $(1,1)$ against $R_t$ versus $(\tfrac12,1)$ against $H_K$ yields a strongly negative interaction $I(1)$ from $-6.2$ to $-15.1$ points in every row of \cref{tab:composition}, and $I(\tfrac12)$ is negative in every cell as well, showing that retaining the recipient's own update directly limits peer gains.

\begin{table}[htbp]
\centering
\footnotesize
\setlength{\tabcolsep}{4.2pt}
\renewcommand{\arraystretch}{1.10}
\caption{Greedy accuracy (\%) on mature Qwen3-1.7B and Qwen3-8B recipients ($K=4128$) across scaling combinations $S_t+a\,u_t+b\,\Delta$, TIES merging, and one-pass peer distillation (OPD from frozen peer $R_s$). L1 and L2 denote recipient Lineage 1 (paired with source Lineage 2) and recipient Lineage 2 (paired with source Lineage 1). \textbf{Bold} marks the highest accuracy per row; \cref{tab:composition:app} reports the 4B boundary pair.}
\label{tab:composition}
\begin{tabular}{@{}ll cc ccccc c@{}}
\toprule
 & & \multicolumn{2}{c}{Baselines} & \multicolumn{5}{c}{Weight Merging $(a,b)$} & \multicolumn{1}{c}{Distill.} \\
\cmidrule(lr){3-4}\cmidrule(lr){5-9}\cmidrule(l){10-10}
Size & Update (Recip.) & $R_t$ & $H_K$ & $(1,1)$ & $(1,\tfrac12)$ & $(\tfrac12,1)$ & TIES & Avg $(\tfrac12,\tfrac12)$ & Peer OPD \\
\midrule
\multicolumn{10}{@{}l}{\emph{$\Ein$ (1{,}024 in-distribution problems)}} \\
\multirow{4}{*}{1.7B}
 & RLVR (L1) & 30.3 & 28.0 & 25.0 & 32.9 & 37.0 & 37.9 & \textbf{39.7} & 39.1 \\
 & RLVR (L2) & 37.5 & 35.4 & 24.1 & 37.2 & 32.6 & 38.7 & \textbf{40.5} & 33.3 \\
 & OPD (L1)  & 30.3 & 28.0 & 25.9 & 34.1 & 35.8 & \textbf{38.0} & 37.7 & \textendash \\
 & OPD (L2)  & 37.5 & 35.4 & 24.2 & 36.8 & 32.7 & 37.1 & \textbf{39.6} & \textendash \\
\cmidrule(l){2-10}
\multirow{4}{*}{8B}
 & RLVR (L1) & 53.0 & 58.4 & 45.8 & 53.5 & 58.2 & \textbf{60.4} & 60.2 & 59.8 \\
 & RLVR (L2) & 58.0 & 49.7 & 45.1 & 57.6 & 52.0 & 58.9 & \textbf{61.3} & 54.4 \\
 & OPD (L1)  & 53.0 & 58.4 & 44.4 & 53.3 & 57.5 & 58.0 & \textbf{59.9} & \textendash \\
 & OPD (L2)  & 58.0 & 49.7 & 49.4 & 57.4 & 52.0 & 57.4 & \textbf{60.5} & \textendash \\
\midrule
\multicolumn{10}{@{}l}{\emph{$\Eext$ (2{,}960 external competition problems)}} \\
\multirow{4}{*}{1.7B}
 & RLVR (L1) & 36.3 & 34.1 & 28.1 & 36.1 & 37.9 & 39.1 & \textbf{41.2} & 39.7 \\
 & RLVR (L2) & 39.4 & 36.2 & 28.7 & 37.7 & 35.2 & 38.6 & \textbf{41.3} & 36.6 \\
 & OPD (L1)  & 36.3 & 34.1 & 29.2 & 35.0 & 38.2 & 38.4 & \textbf{40.0} & \textendash \\
 & OPD (L2)  & 39.4 & 36.2 & 28.8 & 37.8 & 35.4 & 38.9 & \textbf{40.8} & \textendash \\
\cmidrule(l){2-10}
\multirow{4}{*}{8B}
 & RLVR (L1) & 51.6 & 51.2 & 45.9 & 51.6 & 52.5 & 55.0 & \textbf{57.1} & 51.7 \\
 & RLVR (L2) & 50.3 & 48.9 & 46.3 & 52.3 & 51.4 & 54.8 & \textbf{56.6} & 51.0 \\
 & OPD (L1)  & 51.6 & 51.2 & 46.4 & 50.6 & 52.6 & 54.1 & \textbf{55.4} & \textendash \\
 & OPD (L2)  & 50.3 & 48.9 & 46.8 & 53.0 & 51.5 & 53.5 & \textbf{55.4} & \textendash \\
\bottomrule
\end{tabular}
\end{table}

\subsection{Teacher Margin and Merging Operators}
\label{sec:replication}

\begin{figure}[htbp]
\centering
\includegraphics[width=\linewidth]{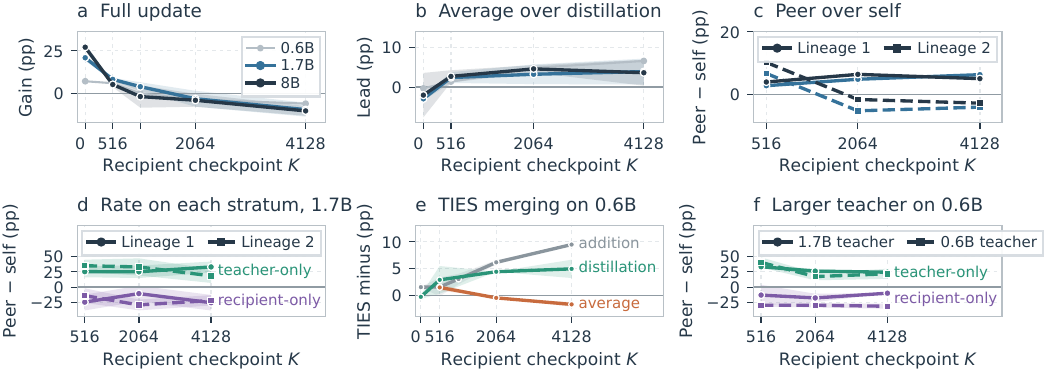}
\caption{The sign reversal and averaging lead replicate at 1.7B and 8B, TIES mitigates addition loss without surpassing averaging at maturity, and a larger teacher halves recipient-only forfeiture ($\Ein$). Panels a, b, and e plot directional means with shaded ranges (0.6B shown in grey in panels a and b); panels c and d show individual lineages, and panel f compares teachers. (a) Full-scale addition flips from $+19$ to $+29$ point gains at $K=0$ to losses at maturity for both 1.7B and 8B. (b) Averaging's lead over peer distillation rises along $K$ at both scales. (c) Peer-minus-self distillation turns negative when the peer teacher is weaker (lineage 2). (d) At 1.7B, peer distillation preserves the teacher-only gain versus recipient-only loss trade in both lineages. (e) TIES improves strongly over plain addition and beats distillation on mature 0.6B recipients, though weight averaging leads from $K=2064$ onward. (f) Distilling 0.6B recipients from a 1.7B teacher cuts recipient-only forfeiture roughly in half.}
\label{fig:replication}
\end{figure}

Whether peer distillation improves aggregate accuracy depends sharply on the teacher's accuracy margin over the recipient.
Across the six mature pairs of Protocol~1, net distillation gain tracks teacher margin with correlation $0.98$ on $\Ein$ and $0.99$ on $\Eext$ (\cref{tab:sixpair}), and on 1.7B and 8B models the peer teacher falls behind the self-teacher whenever the peer teacher is weaker (\cref{fig:replication}c).
Replacing the 0.6B peer teacher with a mature 1.7B teacher raises 0.6B distillation accuracy substantially across all steps (\cref{tab:main_stage}), reaching $21.3\%$ to $25.0\%$ on $\Ein$ and $24.3\%$ to $29.4\%$ on $\Eext$ at $K=4128$.
Although the larger teacher's lead over the self-teacher still declines between $K=516$ and $K=2064$ (\cref{fig:ext}h), it acquires teacher-only problems at similar rates while cutting recipient-only forfeiture from roughly $30$ points down to $10$ to $18$ points (\cref{fig:replication}f).
Because forfeiture drops sharply, larger-teacher distillation matches or outperforms weight averaging at every recipient step.

Comparing merging operators shows that magnitude trimming and sign alignment in TIES merging eliminate almost all of the sharp drop of direct addition.
TIES lifts mature 1.7B and 8B accuracy by $6.7$ to $14.6$ percentage points over plain addition (\cref{tab:composition}) and beats peer distillation across all mature 0.6B, 1.7B, and 8B recipients (\cref{tab:main_stage}, \cref{fig:replication}e).
Yet equal-weight averaging $A_{4128}$ still outperforms TIES in 14 of 16 cells of \cref{tab:composition} and in all four mature 0.6B cells of \cref{tab:main_stage}, demonstrating that scaling down the recipient's own update accounts for the primary gain over direct addition.


\section{Generality, Mechanism Verification, and Parallel-Run Averaging}
\label{sec:generality}

The main experiments in \cref{sec:results,sec:further} pair two lineages per model size under greedy evaluation on mathematics.
To test whether the sign reversal and averaging advantage hold beyond that base setting, we expand 0.6B and 1.7B to three independent lineages (six directed pairs per size alongside the two 8B directions), cross source steps with recipient steps to separate recipient progress from teacher margin, estimate per-problem pass probabilities via 16-sample rollouts to test \cref{prop:firstorder}, evaluate equal-compute parallel-run model soups, and transfer a cross-domain code RLVR update onto mathematics recipients.
Each model in this section is evaluated on a single inference stack and compared problem by problem with its recipient on the same stack, so baseline accuracies differ slightly from \cref{tab:main_stage,tab:composition}.
Confidence intervals resample whole directed pairs so they capture variance across training lineages.

\subsection{Separating Recipient Progress from Teacher Margin Across Lineages}
\label{sec:generality:margin}

Because a fixed mature source loses accuracy advantage as the recipient improves, we cross source checkpoints $R_s[K_s]-S_s$ ($K_s\in\{516,1032,2064,4128\}$) against recipient checkpoints $R_t[K_t]$ ($K_t\in\{0,516,1032,2064,4128\}$) in every directed pair, varying teacher margin $Y(R_s[K_s])-Y(R_t[K_t])$ independently of recipient step $K_t$.
Regressing addition gain on a late-recipient indicator ($K_t\in\{2064,4128\}$ vs.\ $K_t\in\{0,516\}$) and teacher margin shows that late recipients gain $2.8$ to $4.0$ points less than early ones at the same margin across 0.6B and 1.7B on both evaluation sets, with the same negative sign at 8B (\cref{tab:gen:margin}).
On the zero-mean-margin diagonal $K_s=K_t$, mean addition gain on $\Ein$ still drops from $1.8$ points at $K=516$ to $-3.8$ at $K=4128$ (0.6B) and from $-0.1$ to $-9.3$ (1.7B).
Sign-shuffling the mature source update keeps accuracy shifts within $-0.6$ to $1.5$ points at all five recipient steps, whereas the real update swings on $\Ein$ from $+6$ and $+22$ points on SFT checkpoints to $-4$ and $-9$ points at maturity for 0.6B and 1.7B, respectively.

Across all six directed pairs at 0.6B and 1.7B and both pairs at 8B, adding the mature source update improves every single SFT checkpoint ($K=0$) and degrades every single mature checkpoint ($K=4128$) on both evaluation sets (\cref{tab:gen:spread}).
At 0.6B, addition already loses in all six directions at $K=2064$, where lineage 1 reaches its highest accuracy, ruling out any artifact of late-stage overfitting in a single seed.

\begin{table}[htbp]
\centering
\footnotesize
\setlength{\tabcolsep}{5pt}
\renewcommand{\arraystretch}{1.12}
\caption{Addition degrades along recipient progress even at a fixed teacher margin. Ordinary least-squares coefficients regressing addition gain on a late-recipient indicator ($K_t\in\{2064,4128\}$ vs.\ $K_t\in\{0,516\}$) and teacher margin across crossed steps, in percentage points (95\% direction-cluster bootstrap intervals).}
\label{tab:gen:margin}
\begin{tabular}{@{}lccccc@{}}
\toprule
 & & \multicolumn{2}{c}{Late minus early recipient (pp)} & \multicolumn{2}{c}{Gain per point of margin} \\
\cmidrule(lr){3-4}\cmidrule(lr){5-6}
Size & Directions & $\Ein$ & $\Eext$ & $\Ein$ & $\Eext$ \\
\midrule
0.6B & 6 & $-4.0$ \ci{[-5.2,\,-2.7]} & $-3.7$ \ci{[-4.6,\,-2.8]} & $0.45$ & $0.49$ \\
1.7B & 6 & $-2.8$ \ci{[-5.0,\,-0.4]} & $-3.4$ \ci{[-5.0,\,-1.8]} & $0.78$ & $0.74$ \\
8B & 2 & $-5.2$ \ci{[-11.2,\,1.9]} & $-0.8$ \ci{[-4.0,\,2.6]} & $0.70$ & $0.88$ \\
\bottomrule
\end{tabular}
\end{table}

\begin{table}[htbp]
\centering
\footnotesize
\setlength{\tabcolsep}{4pt}
\renewcommand{\arraystretch}{1.12}
\caption{The sign reversal of direct addition recurs in every directed pair at all three model sizes. Gain of the mature source update $R_s[4128]-S_s$ added to recipient checkpoint $R_t[K]$, in percentage points, reported as mean [min, max] across all directed pairs (6 pairs at 0.6B and 1.7B; 2 at 8B).}
\label{tab:gen:spread}
\begin{tabular}{@{}llccccc@{}}
\toprule
Size & Set & $K=0$ & $K=516$ & $K=1032$ & $K=2064$ & $K=4128$ \\
\midrule
0.6B & $\Ein$ & $6.3$ \ci{[3.2,\,9.8]} & $2.8$ \ci{[0.0,\,7.8]} & $-0.6$ \ci{[-3.3,\,2.5]} & $-4.2$ \ci{[-8.1,\,-1.9]} & $-3.8$ \ci{[-8.1,\,-1.1]} \\
 & $\Eext$ & $6.0$ \ci{[2.8,\,9.0]} & $2.1$ \ci{[0.2,\,5.2]} & $-1.2$ \ci{[-2.6,\,0.1]} & $-4.7$ \ci{[-6.6,\,-3.4]} & $-4.7$ \ci{[-7.2,\,-2.4]} \\
1.7B & $\Ein$ & $21.8$ \ci{[18.4,\,25.8]} & $8.0$ \ci{[1.4,\,11.6]} & $2.3$ \ci{[-4.3,\,10.0]} & $-2.7$ \ci{[-7.3,\,2.0]} & $-9.3$ \ci{[-12.1,\,-5.8]} \\
 & $\Eext$ & $16.2$ \ci{[14.8,\,17.9]} & $4.7$ \ci{[0.9,\,7.3]} & $1.3$ \ci{[-2.9,\,4.9]} & $-2.8$ \ci{[-5.7,\,-0.8]} & $-8.5$ \ci{[-11.5,\,-6.8]} \\
8B & $\Ein$ & $27.5$ \ci{[26.8,\,28.3]} & $7.0$ \ci{[4.9,\,9.2]} & $-2.8$ \ci{[-9.2,\,3.5]} & $-4.4$ \ci{[-9.1,\,0.2]} & $-10.0$ \ci{[-12.6,\,-7.3]} \\
 & $\Eext$ & $16.5$ \ci{[15.3,\,17.6]} & $2.4$ \ci{[1.5,\,3.4]} & $-0.9$ \ci{[-5.9,\,4.2]} & $-2.1$ \ci{[-6.7,\,2.4]} & $-4.4$ \ci{[-6.1,\,-2.8]} \\
\bottomrule
\end{tabular}
\end{table}

\subsection{Policy Sharpening and Per-Problem Acquisition}
\label{sec:generality:passk}

To test \cref{prop:firstorder} directly, we draw 16 rollouts per problem at temperature $1.0$ from each recipient checkpoint at 0.6B and 1.7B to estimate per-problem pass probabilities $p_x$ (\cref{tab:gen:passk}).
At both sizes, pass@16 saturates near $K=1032$ while pass@1 continues climbing, directly demonstrating RLVR policy sharpening over the steps where addition turns harmful.
Across teacher-only items of the mature source lineage, the probability that addition acquires a problem rises strongly with the recipient's unbiased $p_x(1-p_x)$: logistic slopes are $6.0$ and $5.4$ at 0.6B and $1.9$ and $2.5$ at 1.7B on $\Ein$ and $\Eext$, confirming the per-problem condition in \cref{eq:bound}.
Because mean $p_x(1-p_x)$ stays flat after $K=1032$, the additional decline beyond $K=1032$ is governed by the second-order remainder---consistent with our scale sweeps, where quarter- and half-scale additions stay within $0.4$ points on average at maturity while full-scale addition drops $3.8$ (0.6B) and $9.3$ (1.7B) points on $\Ein$.
Measuring accuracy as mean@16 for both merged and recipient checkpoints preserves the fixed-margin late-recipient penalty at 0.6B: $-4.7$ \ci{[-5.6,\,-3.0]} on $\Ein$ and $-5.9$ \ci{[-6.6,\,-4.3]} on $\Eext$.

\begin{table}[htbp]
\centering
\footnotesize
\setlength{\tabcolsep}{6pt}
\renewcommand{\arraystretch}{1.12}
\caption{RLVR sharpens policy distributions after $K=1032$, leaving mean $p_x(1-p_x)$ flat while pass@1 keeps rising. Sixteen temperature-$1.0$ samples per problem on $\Ein$ for lineage 1 (other lineages match closely).}
\label{tab:gen:passk}
\begin{tabular}{@{}llccccc@{}}
\toprule
Size & Quantity & $K=0$ & $K=516$ & $K=1032$ & $K=2064$ & $K=4128$ \\
\midrule
0.6B & pass@1 (\%) & $4.1$ & $7.1$ & $11.8$ & $14.9$ & $13.7$ \\
 & pass@16 (\%) & $30.4$ & $37.4$ & $45.6$ & $45.3$ & $43.6$ \\
 & mean $p_x(1-p_x)$ & $0.034$ & $0.051$ & $0.071$ & $0.072$ & $0.068$ \\
1.7B & pass@1 (\%) & $6.4$ & $22.8$ & $28.9$ & $30.3$ & $32.0$ \\
 & pass@16 (\%) & $38.8$ & $62.7$ & $64.9$ & $67.7$ & $66.0$ \\
 & mean $p_x(1-p_x)$ & $0.048$ & $0.104$ & $0.102$ & $0.109$ & $0.102$ \\
\bottomrule
\end{tabular}
\end{table}

\subsection{Equal-Compute Parallel-Run Averaging and Cross-Domain Transfer}
\label{sec:generality:soupcode}

\paragraph{Equal-compute two-run model soups.}
Once RLVR sharpens a single lineage, late optimizer updates add few new solved problems.
Unlike the anchored average $A_K$ of \cref{sec:operations}, which combines $R_t[K]$ with a mature source update on $S_t$, directly averaging two parallel checkpoints stopped at step $K$ forms a two-run model soup $\tfrac12(R_a[K]+R_b[K])$ using the exact same total RLVR steps as one lineage trained for $2K$ steps, with wall-clock parallelism and zero additional training.
Comparing the $K=2064$ soup against each $K=4128$ single lineage (\cref{tab:gen:soup}), the soup leads in all comparisons at 0.6B and 8B and in four of six at 1.7B on each evaluation set (24 of 28 overall).
Earlier in training ($K=1032$ soup vs.\ $K=2064$ single run at 0.6B), the soup stays within $2.1$ points below the longer single run, confirming that parallel averaging pays off specifically after single-lineage sharpening sets in.
Averaging two fully trained lineages ($K=4128$) exceeds both endpoints in all 14 comparisons on $\Ein$ by up to $10.5$ points.
By contrast, extrapolating a single lineage along its own update, $R[K]+\alpha u(K)$ (ExPO~\citep{Zheng2024WeaktoStrongEE}), shows optimal $\alpha$ falling from $0.25$--$0.5$ at $K=516$ to $0$--$0.25$ from $K=1032$ onward and adds at most $2.5$ points.

\begin{table}[htbp]
\centering
\footnotesize
\setlength{\tabcolsep}{5pt}
\renewcommand{\arraystretch}{1.12}
\caption{At equal RLVR compute, a two-run model soup of half-length lineages beats one full-length lineage in 24 of 28 comparisons. Gain of $\tfrac12(R_a[2064]+R_b[2064])$ over $R_a[4128]$ and over $R_b[4128]$, in percentage points, reported as mean [min, max].}
\label{tab:gen:soup}
\begin{tabular}{@{}lccc@{}}
\toprule
Size & Comparisons & $\Ein$ & $\Eext$ \\
\midrule
0.6B & 6 & $5.3$ \ci{[1.6,\,8.2]} & $4.3$ \ci{[2.1,\,6.9]} \\
1.7B & 6 & $2.5$ \ci{[-1.7,\,6.9]} & $0.3$ \ci{[-1.8,\,1.7]} \\
8B & 2 & $4.4$ \ci{[2.0,\,6.8]} & $3.1$ \ci{[2.5,\,3.7]} \\
\bottomrule
\end{tabular}
\end{table}

\paragraph{Cross-domain code update.}
\Cref{prop:firstorder} implies a testable cross-domain prediction: because mathematics RLVR sharpens recipient pass probabilities primarily on mathematics, an update from another domain should encounter higher recipient uncertainty and degrade mature mathematics recipients less than a same-task update.
We train a 1.7B code RLVR lineage for $4128$ steps from lineage-1 SFT on $14{,}448$ code problems from Eurus-2-RL-Data \citep{Cui2025ProcessRT} with binary unit-test rewards, and add $R_{\mathrm{code}}[4128]-S_1$ to the mathematics recipients of lineages 1 and 2 (\cref{tab:gen:code}).
On mathematics $\Ein$, the code update lifts both SFT checkpoints by $8.1$ points and loses only $0.6$ and $4.4$ points at maturity, compared with $5.8$ and $12.0$ points for the same-task math update.
On 500 held-out code problems, the merged checkpoints gain $3.0$ to $17.0$ points across all five recipient steps, fading along $K$ on lineage 1 while remaining above $5$ points on lineage 2 (whose mature checkpoint solves $10.4\%$ of code problems).

\begin{table}[htbp]
\centering
\footnotesize
\setlength{\tabcolsep}{5pt}
\renewcommand{\arraystretch}{1.12}
\caption{A 1.7B code RLVR update incurs smaller losses on mature mathematics recipients than a same-task math update while retaining positive code gains across all recipient steps. Addition gains in percentage points for recipient lineage 1\,/\,2; code pass rate is measured on 500 held-out problems.}
\label{tab:gen:code}
\begin{tabular}{@{}lccccc@{}}
\toprule
Metric and source update & $K=0$ & $K=516$ & $K=1032$ & $K=2064$ & $K=4128$ \\
\midrule
Code pass rate, code update & $17.0$\,/\,$15.0$ & $8.2$\,/\,$9.0$ & $7.2$\,/\,$5.0$ & $4.2$\,/\,$9.6$ & $3.0$\,/\,$11.2$ \\
$\Ein$ math accuracy, code update & $8.1$\,/\,$8.1$ & $0.2$\,/\,$3.0$ & $-2.3$\,/\,$-0.7$ & $2.3$\,/\,$-5.0$ & $-0.6$\,/\,$-4.4$ \\
$\Ein$ math accuracy, math update & $25.8$\,/\,$18.4$ & $9.9$\,/\,$8.7$ & $1.0$\,/\,$4.7$ & $2.0$\,/\,$-5.2$ & $-5.8$\,/\,$-12.0$ \\
\bottomrule
\end{tabular}
\end{table}

\FloatBarrier


\section{Discussion, Scope, and Conclusion}
\label{sec:discussion}

Post-training updates learned by RLVR and OPD behave as portable task vectors that carry their teacher's problem-level signature across independent lineages, yet their effect depends critically on the recipient's training progress.
As a recipient advances along its RLVR trajectory, plasticity toward a transferred update declines while the retained own update interferes with direct addition, flipping net transfer from early gains to mature losses.
Weight averaging and same-size peer distillation separate at the same transition point: once recipient-only capability accumulates, simple weight averaging outperforms direct addition and same-size distillation across 0.6B, 1.7B, and 8B models, matching or exceeding TIES merging at zero training cost.

These empirical patterns reflect a structural contrast between weight-space and behavior-space composition.
On-policy distillation optimizes the student toward the teacher's output distribution across all prompts, continually forfeiting problems solved only by the recipient even when aggregate accuracy looks stable.
Weight averaging operates directly in parameter space, retaining half of the recipient's own update so recipient-only capabilities survive while complementary gains from the source update combine, much as parallel runs complement each other in ensembles \citep{allenzhu2020ensemble}.

For practical post-training pipelines, problem-level counts of teacher-only versus recipient-only items provide a direct operational guide.
When a recipient is early in training or paired with a substantially stronger teacher whose margin offsets forfeiture, on-policy distillation delivers the highest accuracy.
Once parallel same-scale lineages mature and accumulate comparable recipient-only capabilities, weight averaging outperforms both direct addition and same-size distillation, and at equal RLVR compute a two-run model soup of half-length lineages beats a single full-length lineage in 24 of 28 comparisons (\cref{sec:generality:soupcode}).

\paragraph{Scope and limitations.}
Our peer lineages share base model, data order, and optimization protocol while differing only in random seed, which isolates recipient progress cleanly while leaving open how updates from heterogeneous model families compose.
All main experiments evaluate mathematics under greedy decoding within the Qwen3 family (0.6B, 1.7B, and 8B, with the 4B single-lineage collapse reported as a boundary case in \cref{app:ext}); teacher signature and structural controls are measured at 0.6B.
\Cref{sec:generality} extends this scope in four directions---three lineages per size with direction-clustered intervals, crossed steps at fixed teacher margin, 16-sample pass probabilities confirming \cref{prop:firstorder} and mean@16 replication, and a 1.7B code update on mathematics recipients---leaving multi-family replication and open-ended preference objectives to future work.

\paragraph{Reproducibility and code availability.}
\Cref{sec:framework}, \cref{app:implementation}, and \cref{app:geometry} specify the models, datasets, protocols, structural controls, and bootstrap procedures.
Core merging, TIES, control, stratum, geometry, scoring, and \texttt{verl} OPD patch modules, plus sanitized data and scripts reproducing all tables and figures, are released at \url{https://github.com/MasterZhou1/posttrain-arithmetic}.

\clearpage
{\raggedright
\bibliographystyle{plainnat}
\bibliography{arxiv}
}

\clearpage
{\hypersetup{linkcolor=black}
\small
\setcounter{tocdepth}{1}
\tableofcontents
}
\clearpage

\appendix
\crefalias{section}{appendix}\crefalias{subsection}{subappendix}

\section{Training Protocols and Implementation Details}
\label{app:implementation}

\begin{table}[h]
\centering
\footnotesize
\caption{Comparison of Protocol~1 and Protocol~2. Both share the same 14{,}448 mathematics prompts in identical archived order, eight rollouts per prompt, a fresh optimizer per job, learning rate $10^{-6}$, reasoning mode disabled, and 2{,}048-token response cap.}
\label{tab:protocols}
\begin{tabular}{@{}lll@{}}
\toprule
Setting & Protocol~1 & Protocol~2 \\
\midrule
Prompt batch size & 7 & 28 \\
Passes over prompts & 2 & 1 \\
Optimizer updates & 4{,}128 & 2{,}064 (516 collections) \\
Saved checkpoints & every 516 updates & collections 129, 258, 387, 516 \\
OPD loss normalization & stock \texttt{verl} & current-microbatch normalization \\
Used by & lineage RLVR, $3\times 3$ matrix, six-pair OPD & averaging-vs.-OPD passes (\cref{sec:online,sec:replication}) \\
\bottomrule
\end{tabular}
\end{table}

\Cref{tab:protocols} compares the two training protocols.
SFT, shared by both, runs 516 optimizer updates at batch size 56 and learning rate $10^{-6}$.
Under Protocol~2, one collection is a prompt batch of 28 prompts consumed in four optimizer updates.
In stock \texttt{verl} (Protocol~1), the distillation term of the first microbatch on each of the seven actor ranks reads the global token normalization from the preceding optimizer update, normalizing 7 of the 56 responses per update with stale statistics; RLVR is unaffected because its loss refreshes normalization before aggregation.
Protocol~2 refreshes global token normalization on every microbatch.
Re-running one Protocol~1 OPD pass under current-microbatch normalization shifts the checkpoint mean by $+0.16$ points on $\Ein$ and $-0.01$ points on $\Eext$, with terminal differences below half a point; every OPD comparison in the paper stays strictly within one protocol.
The recipient checkpoints $R_r[K]$, the $3\times 3$ OPD matrix, and the six-pair mature OPD passes come from Protocol~1, while the averaging-versus-distillation runs of \cref{sec:online} (including the positive-only and random-deletion variants) come from Protocol~2.

The 1.7B and 8B lineage pairs follow the same data and protocols with the base checkpoint replaced, using Protocol~2 for peer and self-teacher distillation.
TIES merging uses the \texttt{mergekit} implementation with per-tensor magnitude trimming at density $0.2$, sign election by summed magnitude, disjoint mean, and unit scaling, applied to $u_t(K)$ and source update $\Delta$ on $S_t$; density $0.5$ serves as a sensitivity check and preserves all signs.
The larger-teacher condition distills the mature 1.7B checkpoint of the opposite lineage into 0.6B recipients at $K\in\{0,516,2064,4128\}$ under Protocol~2, paired with the archived self-teacher passes as controls.

\FloatBarrier

\section{Operations and Notation Summary}
\label{app:notation}

\Cref{tab:ops} collects all transfer and control operations with their formulas and paper sections, and \cref{tab:notation} summarizes the notation used throughout the paper.

\begin{table}[htbp]
\centering
\footnotesize
\setlength{\tabcolsep}{4.5pt}
\renewcommand{\arraystretch}{1.08}
\caption{Operations on post-training updates studied in this work. Every operation acts on archived checkpoints of a directed pair $(t,s)$ of lineages; $\tau$ denotes structural transforms (identity, top-90\% singular-value projection per matrix, coordinate-wise random sign flip, and negation).}
\label{tab:ops}
\begin{tabular}{@{}llll@{}}
\toprule
Operation & Formula & Recipient & Section \\
\midrule
Addition, scale $\alpha$ & $R_t[K]+\alpha\,\Delta^{\mathrm{R}}_s$, $\alpha\in\{0.25,0.5,1\}$ & $S_t$, $\theta_0$, $R_t[K]$ & \ref{sec:transfer}, \ref{sec:state} \\
Structural transform & $\theta+\tau(\Delta^{\mathrm{R}}_s)$, $\theta+\tau(\Delta^{\mathrm{O}}_{r,s})$ & $\theta_0$, $S_q$ & \ref{sec:transfer} \\
Own-direction extension & $R_t+\alpha\,(\lVert\Delta^{\mathrm{R}}_s\rVert/\lVert\Delta^{\mathrm{R}}_t\rVert)\,\Delta^{\mathrm{R}}_t$ & $R_t$ & \ref{sec:state} \\
Transferred OPD update & $\theta+\Delta^{\mathrm{O}}_{s,s}$ & $S_t$, $R_t$ & \ref{sec:transfer}, \ref{sec:state} \\
Half-own control & $H_K=S_t+\tfrac12 u_t(K)$ & $R_t[K]$ & \ref{sec:state}, \ref{sec:online} \\
Weight averaging & $A_K=S_t+\tfrac12 u_t(K)+\tfrac12\Delta$ & $R_t[K]$ & \ref{sec:state}, \ref{sec:online} \\
TIES merging & trimmed, sign-aligned merge of $u_t(K)$ and $\Delta$ on $S_t$ & $R_t[K]$ & \ref{sec:replication} \\
Linear composition & $S_t+a\,u_t+b\,\Delta$, $a\in\{\tfrac12,1\}$, $b\in\{0,\tfrac12,1\}$ & $R_t$ (1.7B, 8B) & \ref{sec:composition} \\
Peer distillation & $R_t[K]\to\mathrm{OPD}(R_s)$, one pass (Protocol~2) & $R_t[K]$ & \ref{sec:online} \\
Two-run model soup & $\tfrac12(R_a[K]+R_b[K])$ & $R_a[K], R_b[K]$ & \ref{sec:generality:soupcode} \\
\bottomrule
\end{tabular}
\end{table}

\begin{table}[htbp]
\centering
\footnotesize
\setlength{\tabcolsep}{3pt}
\renewcommand{\arraystretch}{1.05}
\caption{Notation summary. Lineage indices $r,s,t$ index lineages within a pair or across the three 0.6B/1.7B lineages (abbreviated L1, L2, L3 in tables), and $q$ denotes the lineage outside a pair.}
\label{tab:notation}
\begin{tabular}{@{}l p{0.58\linewidth}@{}}
\toprule
Symbol & Definition \\
\midrule
\multicolumn{2}{@{}l}{\emph{Checkpoints and axes}} \\
$\theta_0$ & shared base checkpoint \\
$S_r$ & SFT checkpoint of lineage $r$ \\
$R_r[K]$, $R_r$ & RLVR checkpoint of lineage $r$ at step $K$ ($R_r[0]=S_r$; mature endpoint $R_r=R_r[4128]$) \\
$O_{r\to s}$ & Protocol~1 OPD endpoint started from $S_r$ under frozen teacher $R_s$ \\
$O_K$, $O^{\mathrm{self}}_K$ & Protocol~2 one-pass distillation endpoints from $R_t[K]$ under peer teacher $R_s$ and self-teacher $R_t[K]$ \\
collection $J$ & one prompt batch of Protocol~2 (four optimizer updates; saved at $J\in\{129,258,387,516\}$) \\
\addlinespace[2pt]
\multicolumn{2}{@{}l}{\emph{Updates}} \\
$u_t(K)=R_t[K]-S_t$ & recipient's own RLVR update at step $K$ \\
$\dR{s}=R_s-S_s$, $\dO{r,s}=O_{r\to s}-S_r$ & source RLVR update of lineage $s$, and OPD update of student $r$ under teacher $s$ \\
$\Delta$, $T=R_s$ & source update and its frozen teacher \\
$h_{r,s}=S_s-S_r$ & parameter difference between two SFT checkpoints \\
$\tau(\Delta)$ & structural transform (identity, 90\% projection, sign shuffle, or negation; \cref{app:geometry}) \\
\addlinespace[2pt]
\multicolumn{2}{@{}l}{\emph{Operations}} \\
$\theta+\alpha\Delta$ & direct addition at scale $\alpha$ \\
$A_K=S_t+\tfrac12 u_t(K)+\tfrac12\Delta$ & anchored weight average \\
$H_K=S_t+\tfrac12 u_t(K)$ & half-own control \\
$S_t+a\,u_t+b\,\Delta$ & linear composition with own scale $a$ and source scale $b$ (\cref{sec:composition}) \\
Peer OPD, Self OPD & distillation from $R_t[K]$ under frozen peer teacher $R_s$, and under frozen self-teacher $R_t[K]$ \\
$\tfrac12(R_a[K]+R_b[K])$ & equal-step two-run model soup (\cref{sec:generality:soupcode}) \\
\addlinespace[2pt]
\multicolumn{2}{@{}l}{\emph{Evaluation and estimands}} \\
$\Ein$, $\Eext$ & evaluation sets of 1{,}024 in-distribution and 2{,}960 external competition math problems \\
$Y(\theta)$, $g$ & greedy accuracy in percentage points, and net accuracy shift $Y(\theta')-Y(\theta)$ \\
$\mathcal{U}_T$, $\mathcal{U}_R$, $\mathcal{U}_B$, $\mathcal{U}_N$ & teacher-only, recipient-only, both-solved, neither-solved strata (\cref{def:strata}) \\
$w_\sigma$, $r_\sigma$ & stratum weight and rate (acquisition $=r_T$, forfeiture $=-r_R$, retention $=100+r_R$) \\
$B(a,b)$, $I(b)$ & source-update benefit and own-update scaling interaction (\cref{sec:composition}) \\
$\hat a_j(x,y)$ & per-token OPD advantage (\cref{eq:advantage}) \\
\bottomrule
\end{tabular}
\end{table}
\FloatBarrier

\section{Proofs}
\label{app:proofs}

\begin{proof}[Proof of \cref{prop:split}]
The four strata partition $\mathcal{X}$, so $Y(\theta')-Y(\theta)=\tfrac{100}{N}\sum_\sigma\sum_{x\in\mathcal{U}_\sigma}\bigl(c_{\theta'}(x)-c_\theta(x)\bigr)=\sum_\sigma\tfrac{|\mathcal{U}_\sigma|}{N}\,r_\sigma$, which is \cref{eq:strata}. For two recipient steps, $g'-g=\sum_\sigma(w'_\sigma r'_\sigma-w_\sigma r_\sigma)$; adding and subtracting $\sum_\sigma w'_\sigma r_\sigma$ and $\sum_\sigma w_\sigma r'_\sigma$ inside the sum and collecting terms gives \cref{eq:split}.
\end{proof}

\begin{proof}[Proof of \cref{prop:firstorder}]
The expansion is Taylor's theorem with the Lagrange remainder applied to $\alpha\mapsto J(\theta+\alpha\Delta)$, which is twice differentiable because $\pi_\theta$ is. For the bound, the likelihood-ratio identity gives $\nabla p_x=\mathrm{E}_y[v\,\nabla\log\pi_\theta(y\mid x)]$, and since $\mathrm{E}_y[\nabla\log\pi_\theta]=0$ the same expectation equals $\mathrm{E}_y[(v-p_x)\nabla\log\pi_\theta]$. Hence $\langle\nabla p_x,\Delta\rangle=\mathrm{E}_y[(v-p_x)\,\langle\nabla\log\pi_\theta,\Delta\rangle]$, and the Cauchy--Schwarz inequality bounds it by $\sqrt{\mathrm{E}_y[(v-p_x)^2]}\sqrt{\mathrm{E}_y[\langle\nabla\log\pi_\theta,\Delta\rangle^2]}$. For a binary reward $\mathrm{E}_y[(v-p_x)^2]=p_x(1-p_x)$, and the second factor is $\Delta^{\top}F_x\Delta$.
\end{proof}

\FloatBarrier

\section{Per-Cell Tables for Teacher Signature}
\label{app:cells}
\label{app:cells:identity}

\Cref{tab:matrix} lists terminal accuracy across the $3\times 3$ student-by-teacher OPD matrix, and \cref{tab:fingerprint} lists problem-level overlap between transferred OPD updates and direct distillation endpoints under the same versus a third teacher, supporting \cref{sec:transfer}.

\begin{table}[htbp]
\centering
\footnotesize
\caption{Terminal greedy accuracy (\%) of the $3\times 3$ student-by-teacher OPD matrix tracks the teacher column in every row. Cells report $\Ein$ / $\Eext$; diagonal entries pair each SFT checkpoint with its own lineage's mature RLVR teacher.}
\label{tab:matrix}
\begin{tabular}{@{}lccc@{}}
\toprule
Student & Teacher $R_1$ & Teacher $R_2$ & Teacher $R_3$ \\
\midrule
$S_1$ & $14.0$ / $18.6$ & $17.7$ / $20.4$ & $9.9$ / $16.2$ \\
$S_2$ & $13.7$ / $19.1$ & $17.2$ / $20.0$ & $10.9$ / $16.7$ \\
$S_3$ & $14.6$ / $18.3$ & $17.1$ / $20.9$ & $10.4$ / $16.9$ \\
\midrule
Teacher-column variance share & \multicolumn{3}{c}{$98.40\%$ / $95.84\%$} \\
Diagonal minus off-diagonal mean & \multicolumn{3}{c}{$-0.13$ / $-0.11$ points} \\
\bottomrule
\end{tabular}
\end{table}

\begin{table}[htbp]
\centering
\footnotesize
\setlength{\tabcolsep}{4pt}
\renewcommand{\arraystretch}{1.1}
\caption{Adding a transferred OPD update $\dO{s,s}$ to $S_t$ shares more gained and lost problems with direct distillation under the same teacher ($O_{t\to s}$) than under a third teacher ($O_{t\to q}$). Agreement is the fraction of problems with identical greedy correctness.}
\label{tab:fingerprint}
\begin{tabular}{@{}llrrrrrr@{}}
\toprule
& & \multicolumn{2}{c}{Agreement (\%)} & \multicolumn{2}{c}{Gained Jaccard} & \multicolumn{2}{c}{Lost Jaccard} \\
\cmidrule(lr){3-4}\cmidrule(lr){5-6}\cmidrule(lr){7-8}
Transfer & Set & Same & Third & Same & Third & Same & Third \\
\midrule
$\dO{2,2}\to S_1$ & $\Ein$ & $87.30$ & $84.96$ & $0.405$ & $0.217$ & $0.524$ & $0.481$ \\
$\dO{2,2}\to S_1$ & $\Eext$ & $89.12$ & $85.61$ & $0.430$ & $0.264$ & $0.522$ & $0.408$ \\
$\dO{1,1}\to S_2$ & $\Ein$ & $87.01$ & $84.08$ & $0.340$ & $0.190$ & $0.519$ & $0.475$ \\
$\dO{1,1}\to S_2$ & $\Eext$ & $90.47$ & $85.81$ & $0.480$ & $0.286$ & $0.561$ & $0.425$ \\
\bottomrule
\end{tabular}
\end{table}

\FloatBarrier

\section{Scale Sweep, Mature Controls, and Stratum Rates}
\label{app:cells:portability}
\label{app:cells:state}
\label{app:cells:aod}

This appendix provides the per-cell control tables supporting \cref{sec:state,sec:online}: the scale sweep on early and mature recipients (\cref{tab:scale}), mature-recipient controls for both lineages (\cref{tab:state,tab:state2}), Protocol~1 six-pair mature OPD contrasts (\cref{tab:sixpair}), and four-stratum weights, acquisition rates, and retention rates across operations (\cref{tab:stages}).

\begin{table}[htbp]
\centering
\footnotesize
\setlength{\tabcolsep}{4pt}
\renewcommand{\arraystretch}{1.08}
\caption{The source update gains at every scale $\alpha$ on the early recipient ($K=516$) and at no scale on the mature recipient ($K=4128$). Net accuracy shifts in percentage points with 95\% problem-level bootstrap intervals.}
\label{tab:scale}
\begin{tabular}{@{}lllrlrl@{}}
\toprule
Update (Recip.) & Recipient & $\alpha$ & \multicolumn{2}{c}{$\Ein$} & \multicolumn{2}{c}{$\Eext$} \\
\midrule
RLVR (L1) & $R_1[516]$ & $0.25$ & $2.44$ & \ci{[0.39,\,4.49]} & $1.99$ & \ci{[0.81,\,3.18]} \\
RLVR (L1) & $R_1[516]$ & $0.5$ & $7.81$ & \ci{[5.37,\,10.16]} & $6.01$ & \ci{[4.63,\,7.43]} \\
RLVR (L1) & $R_1$ & $0.25$ & $0.59$ & \ci{[-1.66,\,2.73]} & $0.37$ & \ci{[-0.81,\,1.52]} \\
RLVR (L1) & $R_1$ & $0.5$ & $0.10$ & \ci{[-2.25,\,2.44]} & $0.84$ & \ci{[-0.37,\,2.06]} \\
\addlinespace[3pt]
RLVR (L2) & $R_2[516]$ & $0.25$ & $3.32$ & \ci{[1.17,\,5.47]} & $2.06$ & \ci{[0.81,\,3.28]} \\
RLVR (L2) & $R_2[516]$ & $0.5$ & $7.81$ & \ci{[5.37,\,10.35]} & $3.72$ & \ci{[2.36,\,5.03]} \\
RLVR (L2) & $R_2$ & $0.25$ & $-0.59$ & \ci{[-2.93,\,1.76]} & $0.10$ & \ci{[-1.15,\,1.32]} \\
RLVR (L2) & $R_2$ & $0.5$ & $1.07$ & \ci{[-1.27,\,3.52]} & $-0.03$ & \ci{[-1.28,\,1.18]} \\
\bottomrule
\end{tabular}
\end{table}

\begin{table}[htbp]
\centering
\footnotesize
\setlength{\tabcolsep}{4pt}
\renewcommand{\arraystretch}{1.1}
\caption{Lineage-1 control interventions: full-scale addition degrades mature $R_1$, own-direction extension degrades $R_1$ at every scale, and the transferred OPD update flips sign between $S_1$ and $R_1$. Net gains in percentage points with 95\% problem-level intervals.}
\label{tab:state}
\begin{tabular}{@{}llrlrl@{}}
\toprule
Update & Recipient & \multicolumn{2}{c}{$\Ein$} & \multicolumn{2}{c}{$\Eext$} \\
\midrule
$0.25\,\dR{2}$ & $R_1$ & $0.59$ & \ci{[-1.66,\,2.73]} & $0.37$ & \ci{[-0.81,\,1.52]} \\
$0.5\,\dR{2}$ & $R_1$ & $0.10$ & \ci{[-2.25,\,2.44]} & $0.84$ & \ci{[-0.37,\,2.06]} \\
$\dR{2}$ & $R_1$ & $-4.79$ & \ci{[-7.13,\,-2.44]} & $-4.80$ & \ci{[-6.08,\,-3.51]} \\
Own dir., norm of $0.25\,\dR{2}$ & $R_1$ & $-3.81$ & \ci{[-5.96,\,-1.66]} & $-2.87$ & \ci{[-3.99,\,-1.76]} \\
Own dir., norm of $0.5\,\dR{2}$ & $R_1$ & $-9.08$ & \ci{[-11.33,\,-6.74]} & $-11.42$ & \ci{[-12.77,\,-10.03]} \\
$\dO{2,2}$ & $S_1$ & $8.50$ & \ci{[6.25,\,10.74]} & $7.13$ & \ci{[5.78,\,8.48]} \\
$\dO{2,2}$ & $R_1$ & $-4.98$ & \ci{[-7.32,\,-2.64]} & $-4.56$ & \ci{[-5.84,\,-3.24]} \\
\bottomrule
\end{tabular}
\end{table}

\begin{table}[htbp]
\centering
\footnotesize
\setlength{\tabcolsep}{4pt}
\renewcommand{\arraystretch}{1.08}
\caption{Lineage-2 controls, mature weight averages (reported as gained/lost/net problem counts), and half-own controls $H_{4128}$ on both recipients. The bottom block contrasts $A_{4128}$ against $H_{4128}$, isolating the contribution of the source update's half.}
\label{tab:state2}
\begin{tabular}{@{}llrlrl@{}}
\toprule
Operation & Recipient & \multicolumn{2}{c}{$\Ein$} & \multicolumn{2}{c}{$\Eext$} \\
\midrule
Own dir., norm of $0.25\,\dR{1}$ & $R_2$ & $-1.56$ & \ci{[-3.91,\,0.88]} & $-1.39$ & \ci{[-2.60,\,-0.17]} \\
Own dir., norm of $0.5\,\dR{1}$ & $R_2$ & $-4.10$ & \ci{[-6.45,\,-1.56]} & $-3.07$ & \ci{[-4.29,\,-1.86]} \\
$\dO{1,1}$ & $S_2$ & $6.93$ & \ci{[4.59,\,9.28]} & $6.49$ & \ci{[5.14,\,7.87]} \\
$\dO{1,1}$ & $R_2$ & $-5.47$ & \ci{[-7.91,\,-3.03]} & $-6.28$ & \ci{[-7.60,\,-5.00]} \\
Average $S_2+\tfrac12\dR{2}+\tfrac12\dR{1}$ & $R_2$ & $108/68/{+}40$ & & $234/147/{+}87$ & \\
Average $S_1+\tfrac12\dR{1}+\tfrac12\dR{2}$ & $R_1$ & $125/55/{+}70$ & & $267/113/{+}154$ & \\
\midrule
Half-own $H_{4128}=S_1+\tfrac12\dR{1}$ & $R_1$ & $-1.46$ & \ci{[-3.91,\,0.98]} & $1.08$ & \ci{[-0.20,\,2.37]} \\
Half-own $H_{4128}=S_2+\tfrac12\dR{2}$ & $R_2$ & $-2.25$ & \ci{[-4.69,\,0.29]} & $-0.74$ & \ci{[-2.03,\,0.54]} \\
Average $A_{4128}$ of lineage 1 & $H_{4128}$ & $8.30$ & \ci{[5.66,\,10.84]} & $4.12$ & \ci{[2.77,\,5.47]} \\
Average $A_{4128}$ of lineage 2 & $H_{4128}$ & $6.15$ & \ci{[3.71,\,8.59]} & $3.68$ & \ci{[2.33,\,5.03]} \\
\bottomrule
\end{tabular}
\end{table}

\begin{table}[htbp]
\centering
\footnotesize
\renewcommand{\arraystretch}{1.08}
\caption{Under Protocol~1, peer-teacher OPD passes from the three mature 0.6B recipients trade recipient-only losses against teacher-only gains across all six directed pairs. Entries report peer-minus-self contrasts averaged over saved checkpoints (percentage points with 95\% intervals), terminal gain over start, and correlation with teacher margin.}
\label{tab:sixpair}
\begin{tabular}{@{}lrlrl@{}}
\toprule
Quantity & \multicolumn{2}{c}{$\Ein$} & \multicolumn{2}{c}{$\Eext$} \\
\midrule
Peer minus self, recipient-only & $-23.06$ & \ci{[-26.88,\,-19.29]} & $-27.41$ & \ci{[-29.95,\,-24.87]} \\
Peer minus self, teacher-only & $23.85$ & \ci{[20.63,\,27.11]} & $26.68$ & \ci{[24.20,\,29.10]} \\
Peer teacher, terminal gain over start & $-0.78$ & & $-0.01$ & \\
Correlation of terminal gain with teacher margin & $0.98$ & & $0.99$ & \\
\bottomrule
\end{tabular}
\end{table}

\begin{table}[htbp]
\centering
\scriptsize
\setlength{\tabcolsep}{3.0pt}
\renewcommand{\arraystretch}{1.15}
\caption{Problem-level stratum weights ($w_T$, $w_R$), teacher-only acquisition rates (accuracy \% on $\mathcal{U}_T$), and recipient-only retention rates (accuracy \% on $\mathcal{U}_R$) across recipient steps $K$ on Qwen3-0.6B. L1 and L2 denote recipient Lineage 1 (source Lineage 2) and recipient Lineage 2 (source Lineage 1). Higher acquisition reflects stronger transfer from the peer; higher retention reflects less forfeiture of recipient-only problems.}
\label{tab:stages}
\resizebox{\linewidth}{!}{%
\begin{tabular}{@{}l *{12}{r}@{}}
\toprule
 & \multicolumn{4}{c}{$K=516$} & \multicolumn{4}{c}{$K=2064$} & \multicolumn{4}{c}{$K=4128$} \\
\cmidrule(lr){2-5}\cmidrule(lr){6-9}\cmidrule(l){10-13}
 & \multicolumn{2}{c}{L1} & \multicolumn{2}{c}{L2} & \multicolumn{2}{c}{L1} & \multicolumn{2}{c}{L2} & \multicolumn{2}{c}{L1} & \multicolumn{2}{c}{L2} \\
\cmidrule(lr){2-3}\cmidrule(lr){4-5}\cmidrule(lr){6-7}\cmidrule(lr){8-9}\cmidrule(lr){10-11}\cmidrule(l){12-13}
Quantity (\%) & $\Ein$ & $\Eext$ & $\Ein$ & $\Eext$ & $\Ein$ & $\Eext$ & $\Ein$ & $\Eext$ & $\Ein$ & $\Eext$ & $\Ein$ & $\Eext$ \\
\midrule
\multicolumn{13}{@{}l}{\emph{Stratum weights}} \\
\quad Teacher-only $w_T$   & 12.3 & 11.1 & 10.1 & 8.0  & 8.8  & 7.1  & 7.9  & 5.9  & 9.5  & 8.2  & 7.2  & 6.4  \\
\quad Recipient-only $w_R$ & 4.3  & 4.5  & 5.4  & 5.0  & 8.3  & 7.7  & 8.7  & 7.8  & 7.2  & 6.4  & 9.5  & 8.2  \\
\addlinespace[2pt]
\multicolumn{13}{@{}l}{\emph{Teacher-only acquisition} (accuracy on $\mathcal{U}_T$)} \\
\quad Addition             & 48.4 & 58.7 & 48.5 & 53.2 & 30.0 & 35.5 & 30.9 & 34.5 & 25.8 & 28.8 & 28.4 & 30.3 \\
\quad Weight average $A_K$ & 42.1 & 51.4 & 38.8 & 47.7 & 41.1 & 50.7 & 40.7 & 55.2 & 43.3 & 55.1 & 45.9 & 54.3 \\
\quad Peer OPD             & 61.9 & 61.4 & 45.6 & 54.9 & 41.1 & 47.9 & 34.6 & 54.0 & 47.4 & 53.1 & 40.5 & 61.7 \\
\quad Self OPD             & 13.5 & 17.0 & 13.6 & 18.6 & 17.8 & 28.9 & 23.5 & 34.5 & 17.5 & 29.6 & 27.0 & 28.2 \\
\addlinespace[2pt]
\multicolumn{13}{@{}l}{\emph{Recipient-only retention} (accuracy on $\mathcal{U}_R$)} \\
\quad Addition             & 43.2 & 19.4 & 25.5 & 27.7 & 27.1 & 33.0 & 25.8 & 30.4 & 20.3 & 31.9 & 20.6 & 26.7 \\
\quad Weight average $A_K$ & 36.4 & 38.8 & 45.5 & 47.3 & 43.5 & 52.9 & 48.3 & 48.3 & 50.0 & 62.2 & 51.5 & 58.0 \\
\quad Peer OPD             & 29.5 & 20.1 & 16.4 & 29.1 & 25.9 & 29.1 & 28.1 & 25.7 & 23.0 & 33.0 & 21.6 & 23.9 \\
\quad Self OPD             & 61.4 & 53.7 & 43.6 & 51.4 & 58.8 & 57.7 & 53.9 & 62.6 & 50.0 & 59.6 & 56.7 & 55.1 \\
\bottomrule
\end{tabular}}
\end{table}

\FloatBarrier

\section{Within-Pass Distillation Dynamics and Variants}
\label{app:dynamics}

\begin{figure}[htbp]
\centering
\includegraphics[width=\linewidth]{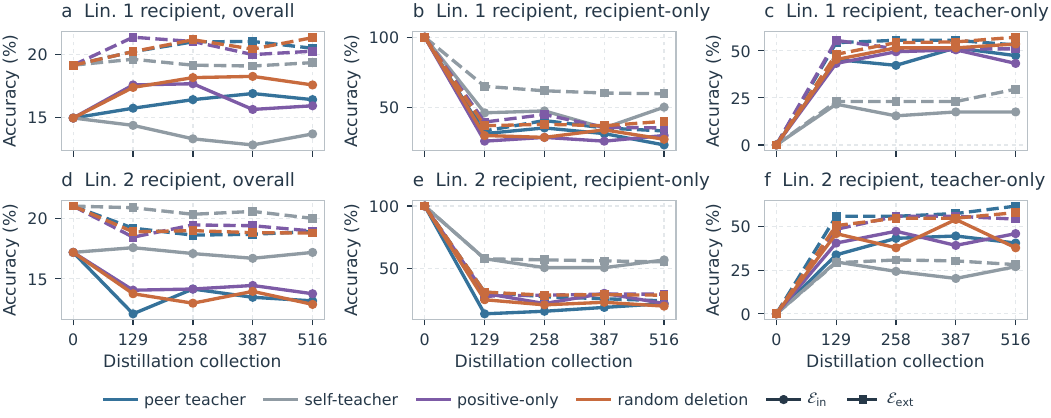}
\caption{All peer-teacher distillation variants forfeit recipient-only problems from the first save onward on mature 0.6B recipients. Curves track accuracy across Protocol~2 collections for peer, self-teacher, positive-only, and random-deletion variants; zeroing negative advantages (positive-only) still forfeits most recipient-only items.}
\label{fig:online}
\end{figure}

This appendix tracks distillation progress inside the Protocol~2 pass (collections $J\in\{129,258,387,516\}$).
\Cref{tab:online} compares Peer OPD against Self OPD on mature recipients at every saved collection, and \cref{tab:variants,fig:online} report all four distillation variants (peer, self, positive-only, and random-deletion).

\begin{table}[htbp]
\centering
\footnotesize
\setlength{\tabcolsep}{4pt}
\renewcommand{\arraystretch}{1.1}
\caption{Peer minus self-teacher distillation accuracy (percentage points, $\Ein$ / $\Eext$) at each saved collection of the Protocol~2 pass from mature 0.6B recipients. Direction L1 has $74/188$ recipient-only and $97/243$ teacher-only items (L2 has the reverse).}
\label{tab:online}
\begin{tabular}{@{}llrrrr@{}}
\toprule
Recipient & Stratum & $J=129$ & $258$ & $387$ & $516$ \\
\midrule
L1 & overall & $1.37$ / $0.61$ & $3.13$ / $1.86$ & $4.10$ / $1.96$ & $2.73$ / $1.15$ \\
L1 & recipient-only & $-14.86$ / $-31.91$ & $-12.16$ / $-21.28$ & $-4.05$ / $-25.00$ & $-27.03$ / $-26.60$ \\
L1 & teacher-only & $23.71$ / $31.28$ & $26.80$ / $32.51$ & $34.02$ / $32.51$ & $29.90$ / $23.46$ \\
\addlinespace[3pt]
L2 & overall & $-5.47$ / $-1.69$ & $-2.93$ / $-1.72$ & $-3.22$ / $-1.89$ & $-4.00$ / $-1.08$ \\
L2 & recipient-only & $-44.33$ / $-26.75$ & $-35.05$ / $-29.63$ & $-31.96$ / $-30.45$ & $-35.05$ / $-31.28$ \\
L2 & teacher-only & $4.05$ / $26.60$ & $18.92$ / $25.00$ & $24.32$ / $27.13$ & $13.51$ / $33.51$ \\
\bottomrule
\end{tabular}
\end{table}

\begin{table}[htbp]
\centering
\footnotesize
\setlength{\tabcolsep}{4pt}
\caption{Correct problem counts ($\Ein$ / $\Eext$) across all four Protocol~2 distillation variants from mature 0.6B recipients ($R_1$ starts at $153/567$; $R_2$ at $176/622$). Stratum sizes are $74/188$ recipient-only and $97/243$ teacher-only for L1, reversed for L2.}
\label{tab:variants}
\begin{tabular}{@{}lllrrrr@{}}
\toprule
Recipient & Variant & Stratum & $J=129$ & $258$ & $387$ & $516$ \\
\midrule
$R_1$ & peer ($R_2$) & overall & $161/599$ & $168/622$ & $173/623$ & $168/607$ \\
$R_1$ & self ($R_1$) & overall & $147/581$ & $136/567$ & $131/565$ & $140/573$ \\
$R_1$ & positive-only & overall & $180/633$ & $181/623$ & $160/592$ & $163/600$ \\
$R_1$ & random deletion & overall & $178/599$ & $186/627$ & $187/605$ & $180/632$ \\
$R_1$ & peer ($R_2$) & recipient-only & $23/62$ & $26/76$ & $23/66$ & $17/62$ \\
$R_1$ & self ($R_1$) & recipient-only & $34/122$ & $35/116$ & $26/113$ & $37/112$ \\
$R_1$ & positive-only & recipient-only & $19/74$ & $21/84$ & $19/67$ & $22/66$ \\
$R_1$ & random deletion & recipient-only & $22/69$ & $21/71$ & $25/69$ & $20/75$ \\
$R_1$ & peer ($R_2$) & teacher-only & $44/132$ & $41/135$ & $50/135$ & $46/129$ \\
$R_1$ & self ($R_1$) & teacher-only & $21/56$ & $15/56$ & $17/56$ & $17/72$ \\
$R_1$ & positive-only & teacher-only & $42/135$ & $48/124$ & $49/124$ & $42/124$ \\
$R_1$ & random deletion & teacher-only & $44/117$ & $50/132$ & $50/133$ & $52/139$ \\
\midrule
$R_2$ & peer ($R_1$) & overall & $124/568$ & $145/551$ & $138/553$ & $135/560$ \\
$R_2$ & self ($R_2$) & overall & $180/618$ & $175/602$ & $171/609$ & $176/592$ \\
$R_2$ & positive-only & overall & $144/546$ & $145/576$ & $148/574$ & $141/561$ \\
$R_2$ & random deletion & overall & $141/559$ & $133/562$ & $143/557$ & $132/556$ \\
$R_2$ & peer ($R_1$) & recipient-only & $13/75$ & $15/66$ & $18/62$ & $21/58$ \\
$R_2$ & self ($R_2$) & recipient-only & $56/140$ & $49/138$ & $49/136$ & $55/134$ \\
$R_2$ & positive-only & recipient-only & $29/67$ & $21/69$ & $29/71$ & $21/71$ \\
$R_2$ & random deletion & recipient-only & $24/75$ & $20/69$ & $22/70$ & $19/69$ \\
$R_2$ & peer ($R_1$) & teacher-only & $25/105$ & $32/105$ & $33/108$ & $30/116$ \\
$R_2$ & self ($R_2$) & teacher-only & $22/55$ & $18/58$ & $15/57$ & $20/53$ \\
$R_2$ & positive-only & teacher-only & $30/91$ & $35/105$ & $29/105$ & $34/102$ \\
$R_2$ & random deletion & teacher-only & $34/95$ & $28/103$ & $40/103$ & $28/109$ \\
\bottomrule
\end{tabular}
\end{table}

\begin{figure}[htbp]
\centering
\includegraphics[width=\linewidth]{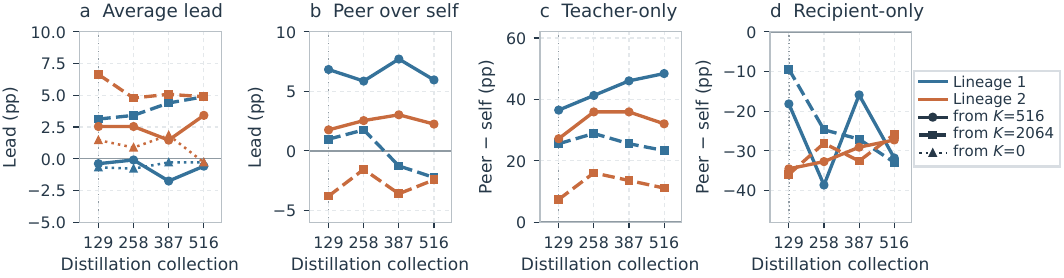}
\caption{Weight averaging leads peer distillation at every intermediate save from $K=2064$ onward, while peer-teacher forfeiture emerges by the first save (Protocol~2, $\Ein$). One collection is one prompt batch of four optimizer updates, saved every $129$ collections from three recipient steps $K$. (a) Averaging lead over peer distillation. (b) Peer-teacher minus self-teacher lead changes sign for lineage 1 from $K=2064$. (c, d) Teacher-only gains and recipient-only losses appear by collection $129$.}
\label{fig:dynamics}
\end{figure}

\Cref{fig:dynamics} tracks passes started from $K\in\{0,516,2064\}$: from $K=2064$ onward, weight averaging leads peer distillation at every save, while teacher-only acquisition and recipient-only forfeiture emerge by the first save ($J=129$, i.e., 516 optimizer updates).

\FloatBarrier

\section{External Benchmark Curves and 4B Boundary Case}
\label{app:ext}
\label{app:replication}

\begin{figure}[htbp]
\centering
\includegraphics[width=\linewidth]{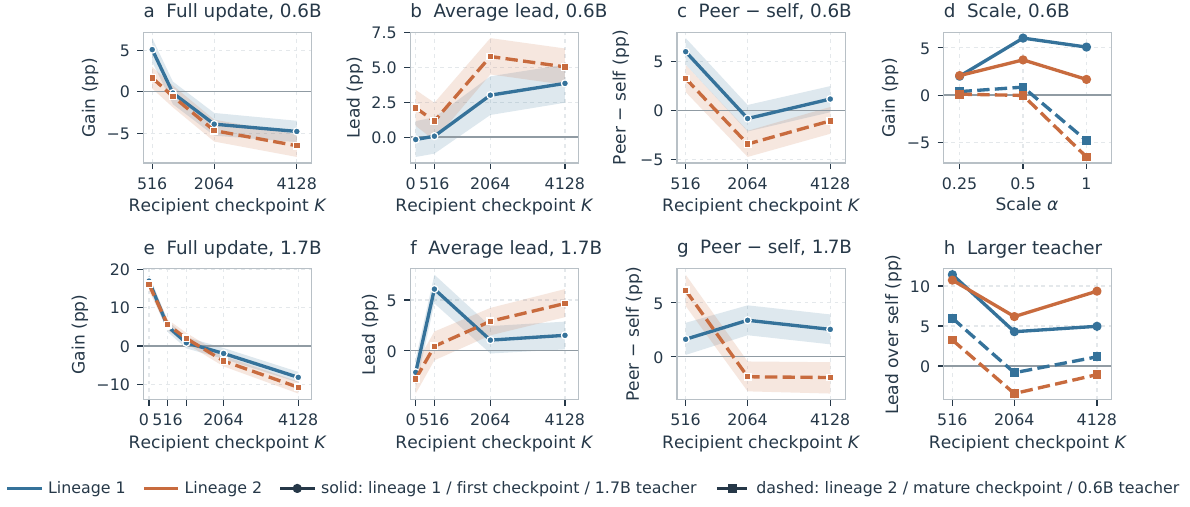}
\caption{The sign reversal, averaging lead, and larger-teacher forfeiture reduction all replicate on the external benchmark $\Eext$. Panels mirror \cref{fig:state}a,c, \cref{fig:stage}a,b, the 1.7B curves of \cref{fig:replication}, and the larger-teacher contrast, with 95\% problem-level intervals in a--c and e--g. (a--d) 0.6B pair: full-scale addition flips sign, weight averaging leads from $K=2064$, peer-minus-self drops after $K=516$, and mature recipients gain at no scale. (e--g) 1.7B pair. (h) 1.7B teacher vs.\ 0.6B teacher on 0.6B recipients.}
\label{fig:ext}
\end{figure}

\Cref{fig:ext} repeats the main $\Ein$ curves on the external benchmark $\Eext$.
The sign reversal of direct addition and the lead of weight averaging from $K=2064$ onward recur on $\Eext$ at both 0.6B and 1.7B, and the peer teacher's lead over self-teacher distillation declines from $K=516$ to $K=2064$ at 0.6B and in lineage 2 at 1.7B.

\paragraph{Qwen3-4B single-lineage collapse boundary case.}
The 4B pair illustrates a boundary regime in which one peer lineage collapses during RLVR: lineage 1 solves 481 of 1{,}024 problems on $\Ein$ at $K=2064$ before dropping to 37 ($3.6\%$) at $K=4128$, whereas lineage 2 reaches 536 ($52.3\%$) at $K=4128$.
Each mature recipient therefore meets a source update far weaker or far stronger than itself.
Adding the strong lineage's full update shifts the collapsed recipient by only $0.3$ points on $\Ein$, while adding the collapsed lineage's update degrades the strong recipient by $49$ points.
Across the sixteen $I(\tfrac12)$ and $I(1)$ interactions derived from \cref{tab:composition:app}, bootstrap 95\% intervals are strictly negative in seven cells, positive in three, and contain zero in six.
Here a positive interaction marks a smaller loss rather than a gain: the OPD (L2) configuration accounts for all three positive cells, where adding half the collapsed source update lowers $\Ein$ accuracy by $15$ points at full own scale versus $24$ points at half own scale.
Main-text counts exclude this collapsed pair.

\begin{table}[htbp]
\centering
\footnotesize
\setlength{\tabcolsep}{4.6pt}
\renewcommand{\arraystretch}{1.10}
\caption{Greedy accuracy (\%) for the Qwen3-4B boundary pair ($K=4128$), where Lineage 1 collapses during RLVR ($3.6\%$ on $\Ein$). L1 and L2 denote recipient Lineage 1 and Lineage 2, each paired with the peer update across scaling combinations $S_t+a\,u_t+b\,\Delta$ and TIES merging.}
\label{tab:composition:app}
\begin{tabular}{@{}ll cc ccccc@{}}
\toprule
 & & \multicolumn{2}{c}{Baselines} & \multicolumn{5}{c}{Weight Merging $(a,b)$} \\
\cmidrule(lr){3-4}\cmidrule(l){5-9}
Eval Set & Update (Recip.) & $R_t$ & $H_K$ & $(1,1)$ & $(1,\tfrac12)$ & $(\tfrac12,1)$ & TIES & Avg $(\tfrac12,\tfrac12)$ \\
\midrule
\multirow{4}{*}{$\Ein$}
 & RLVR (L1) & 3.6  & 27.0 & 3.9  & 4.1  & 29.8 & 19.2 & \textbf{34.1} \\
 & RLVR (L2) & 52.3 & \textbf{55.9} & 3.1  & 30.9 & 3.6  & 17.0 & 32.5 \\
 & OPD (L1)  & 3.6  & 27.0 & 3.3  & 3.8  & 29.7 & 17.3 & \textbf{32.1} \\
 & OPD (L2)  & 52.3 & \textbf{55.9} & 3.7  & 37.0 & 4.0  & 19.4 & 31.8 \\
\midrule
\multirow{4}{*}{$\Eext$}
 & RLVR (L1) & 8.8  & 34.0 & 6.6  & 7.1  & 34.3 & 31.1 & \textbf{38.6} \\
 & RLVR (L2) & \textbf{47.6} & 47.3 & 6.7  & 33.9 & 7.6  & 30.5 & 37.9 \\
 & OPD (L1)  & 8.8  & 34.0 & 7.1  & 7.3  & 34.3 & 28.5 & \textbf{38.5} \\
 & OPD (L2)  & \textbf{47.6} & 47.3 & 11.3 & 39.3 & 7.4  & 32.0 & 36.1 \\
\bottomrule
\end{tabular}
\end{table}

\FloatBarrier

\section{Parameter-Space Geometry and Bootstrap Protocol}
\label{app:geometry}

\paragraph{Structural transforms.}
For a recipient checkpoint $\theta$ and source update $\Delta$, an intervention materializes $\theta+\tau(\Delta)$ in training precision and measures greedy addition gain $g(\theta;\tau(\Delta))$ (\cref{eq:gain}).
The identity transform leaves $\Delta$ unchanged; projection retains in each 2D+ weight matrix the leading singular directions capturing $90\%$ of squared singular values; sign shuffle multiplies each coordinate by an independent random $\pm 1$ sign; negation returns $-\Delta$.
\Cref{tab:realized} verifies realized transform geometry after materialization.
Scaled, own-direction, averaged, and transferred checkpoints are computed in FP32 and saved in training precision (BF16).

\begin{table}[htbp]
\centering
\footnotesize
\renewcommand{\arraystretch}{1.0}
\caption{Realized geometry of structural transforms after materialization in training precision across both RLVR and OPD updates. The per-matrix $90\%$ singular-value threshold retains $98\%$ of total squared-norm energy.}
\label{tab:realized}
\begin{tabular}{@{}lccc@{}}
\toprule
Transform & Cosine with full update & Norm ratio & Squared-norm energy \\
\midrule
Projection (90\% per matrix) & $0.9726$ to $0.9747$ & $0.9897$ to $0.9905$ & $0.9796$ to $0.9811$ \\
Sign shuffle & $0.0007$ to $0.0013$ & $0.9993$ to $0.9994$ & $0.9986$ to $0.9988$ \\
Negation & $-0.9987$ & $0.9987$ to $0.9990$ & $0.9974$ to $0.9980$ \\
\bottomrule
\end{tabular}
\end{table}

\paragraph{Comparing RLVR and OPD updates.}
Across the six directed pairs of 0.6B lineages, fitting $\dO{r,s}\approx a\,h_{r,s}+b\,\dR{s}$ yields $a=0.030$, $b=0.411$, residual energy $0.816$, norm ratio $0.960$, and cosine $0.429$ between $\dO{r,s}$ and $\dR{s}$.
The OPD update reproduces its teacher's problem-level signature while remaining distinct from both $\dR{s}$ and the SFT difference $h_{r,s}$.

\paragraph{Geometry of realized updates.}
\Cref{tab:geom} summarizes parameter geometry computed in FP32 with tied embeddings counted once.
Concentration is measured by normalized effective support $P_{\mathrm{eff}}/N=(\sum\delta^2)^2/(N\sum\delta^4)$ (smaller values indicate higher concentration).
SFT updates concentrate $28\%$ of energy in embeddings, whereas mature RLVR and peer-OPD updates are more dispersed across transformer layers.
Own RLVR updates disperse along training, from $P_{\mathrm{eff}}/N=6.4\%$ at $K=516$ to $15.0\%$ at $K=4128$.
The peer-OPD update $O_{4128}-R_t$ has negative cosine with $u_t$ across all 28 layers and positive cosine with $\dR{s}$ and the teacher difference $\gamma_T=R_s-R_t$; its projection onto $\gamma_T$ grows from $0.15$--$0.17$ to $0.28$--$0.29$ over the pass, yet the line toward $R_s$ carries only $16\%$ to $18\%$ of its energy and Euclidean distance to $R_s$ shrinks by $6\%$ and $4\%$.
The two mature RLVR updates have global cosine $0.03$ despite $41\%$ overlap among their largest-magnitude coordinates.
For static merges, FP32 $A_K-H_K$ preserves the sign of $\tfrac12\dR{s}$ on every coordinate (projection $1.0003$--$1.0005$), while BF16 rounding leaves stored $A_K-H_K$ with norm ratio $1.27$--$1.30$ and cosine $0.77$--$0.79$ to nominal $\tfrac12\dR{s}$.

\begin{table}[htbp]
\centering
\footnotesize
\setlength{\tabcolsep}{4pt}
\renewcommand{\arraystretch}{1.0}
\caption{Parameter geometry of realized 0.6B updates (lineage 1 / lineage 2): effective support $P_{\mathrm{eff}}/N$ (\%), RMS coordinate change ($\times 10^{-5}$), embedding energy share, and cosines with own mature update $u_t=R_t-S_t$ and teacher difference $\gamma_T=R_s-R_t$.}
\label{tab:geom}
\begin{tabular}{@{}lrrrrr@{}}
\toprule
Update & Effective support & RMS & Embedding share & $\cos(\cdot,u_t)$ & $\cos(\cdot,\gamma_T)$ \\
\midrule
SFT $S_t-\theta_0$ & $10.6$ / $10.7$ & $5.55$ / $5.55$ & $0.278$ / $0.277$ & & \\
RLVR $R_t-S_t$ & $15.0$ / $15.2$ & $5.77$ / $5.86$ & $0.038$ / $0.041$ & $1$ & \\
RLVR $R_t[516]-S_t$ & $6.4$ / $6.5$ & & & & \\
Peer OPD $O_{4128}-R_t$ & $14.9$ / $14.9$ & $5.72$ / $5.74$ & $0.026$ / $0.028$ & $-0.29$ / $-0.27$ & $0.43$ / $0.41$ \\
Self OPD $O^{\mathrm{self}}_{4128}-R_t$ & $9.0$ / $8.3$ & $2.87$ / $2.64$ & $0.052$ / $0.058$ & $0.003$ / $0.003$ & \\
Peer OPD from $R_t[2064]$ & $14.0$ / $14.1$ & & & $-0.18$ / $-0.16$ & $0.42$ / $0.40$ \\
\bottomrule
\end{tabular}
\end{table}

\paragraph{Parameter path of two-pass distillation.}
Under Protocol~1, each mature checkpoint $R_t$ is distilled for two passes under peer teacher $R_s$ across all six directed pairs.
Placing each saved checkpoint $\theta_k$ in the basis $y_k=\theta_k-S_t\approx a_k\dR{t}+b_k\dR{s}+c_k h_{t,s}$ (condition number $<7$ in every pair) locates $R_t$ at $(1,0,0)$, the sum $R_t+\dR{s}$ at $(1,1,0)$, the transferred point $S_t+\dR{s}$ at $(0,1,0)$, and the teacher $R_s$ at $(0,1,1)$.
Normalized distance to reference $Q$ is $D_Q(k)=\lVert\theta_k-Q\rVert/\lVert Q-R_t\rVert$.
Across all six pairs, coordinates move from $(0.853,0.170,0.007)$ at step 516 to $(0.674,0.371,0.028)$ at step 4128 while residual energy outside the three-vector span grows from $35\%$ to $62\%$ (\cref{tab:distances}), and $D_{\mathrm{sum}}>1$ at all 48 readings: distillation retracts part of $u_t$ and moves toward $R_s$ in function without interpolating toward the sum in weight space.

\begin{table}[htbp]
\centering
\footnotesize
\renewcommand{\arraystretch}{1.0}
\caption{Normalized distances and residual energy along the Protocol~1 peer-OPD path from mature 0.6B recipients (equal-cell means over all six directed pairs).}
\label{tab:distances}
\begin{tabular}{@{}rrrrr@{}}
\toprule
Distillation step $k$ & $D_{\mathrm{sum}}$ & $D_{\mathrm{transferred}}$ & $D_{\mathrm{teacher}}$ & Residual energy \\
\midrule
$0$ & $1.000$ & $1.000$ & $1.000$ & $0.000$ \\
$516$ & $1.065$ & $0.961$ & $0.963$ & $0.352$ \\
$1032$ & $1.099$ & $0.949$ & $0.952$ & $0.452$ \\
$1548$ & $1.126$ & $0.947$ & $0.949$ & $0.506$ \\
$2064$ & $1.151$ & $0.948$ & $0.950$ & $0.542$ \\
$2580$ & $1.170$ & $0.951$ & $0.953$ & $0.566$ \\
$3096$ & $1.189$ & $0.955$ & $0.957$ & $0.587$ \\
$3612$ & $1.208$ & $0.961$ & $0.962$ & $0.605$ \\
$4128$ & $1.227$ & $0.967$ & $0.967$ & $0.620$ \\
\bottomrule
\end{tabular}
\end{table}

\paragraph{Realized signal of distillation variants.}
The positive-only variant zeroes every negative token advantage, while random deletion drops tokens at random within 16 magnitude-rank bins matching positive counts per bin.
Over the first 129 collections of $R_1$, positive-only retains a median fraction $0.774$ of nonzero-advantage tokens per microbatch (logged gradient norm $0.448$) versus $0.396$ (gradient norm $0.818$) for random deletion.

\paragraph{Bootstrap protocol.}
Problem-level bootstrap resamples evaluation items within each benchmark with replacement (10{,}000 draws for scale-sweep interventions; 2{,}000 for RLVR trajectory and distillation cells), sharing draws across paired contrasts and weighting lineages equally after resampling.
Six-pair Protocol~1 passes use resampling stratified across the four endpoint correctness strata.
Direction-clustered intervals in \cref{sec:generality} resample whole directed pairs with replacement (2{,}000 draws).

\end{document}